\ifx\XeTeXversion\undefined\pdfoutput=1\fi
\documentclass[11pt]{article}
\PassOptionsToPackage{table}{xcolor}
\usepackage[preprint]{acl}
\usepackage{times}
\usepackage{latexsym}
\usepackage[T1]{fontenc}
\usepackage[utf8]{inputenc}
\usepackage{microtype}
\usepackage{graphicx}
\usepackage{booktabs}
\usepackage{amsmath}
\usepackage{amssymb}
\usepackage{framed}
\usepackage[normalem]{ulem}
\usepackage{placeins}
\usepackage{tikz}

\usetikzlibrary{
    positioning,
    calc,
    arrows.meta,
    shapes.geometric,
    backgrounds,
    fit
}

\newcommand{\ie}{\textit{i.e.},\ }
\newcommand{\eg}{\textit{e.g.},\ }

\title{RhetoriFact: Disentangling Rhetorical Invariance and Factual Discrimination in Evidence-Grounded LLM Judges}

\author{
  \begin{tabular}[t]{ccc}
    \textbf{Juan Xu} & \hspace{1.2em}\textbf{Yicheng Liu}\hspace{1.2em} & \textbf{Kaitao Song} \\
    {\normalsize\texttt{juanx999768@apple.com}} & \hspace{1.2em}{\normalsize\texttt{liu\_yicheng@apple.com}}\hspace{1.2em} & {\normalsize\texttt{kaitao\_song@apple.com}}
  \end{tabular}
}

\begin{document}
\maketitle

\begin{abstract}
Large language models (LLMs) increasingly serve as automated judges across diverse evaluation tasks, owing to their strong language understanding and reasoning capabilities. To evaluate factual accuracy reliably, LLM judges are commonly grounded with reference evidence, yet they remain sensitive to rhetorical style. Here, rhetorical style refers to how information is linguistically expressed and framed, encompassing lexical choice, syntax, attribution, and contextual elaboration. Under this source-grounded setting, we disentangle two fundamental dimensions of evaluation behavior: \emph{Factual Discrimination} and \emph{Rhetorical Invariance}. Specifically, we introduce \textbf{RhetoriFact}, a benchmark of 2,445 validated WiCE claim groups that orthogonally vary factual support and rhetorical framing. Evaluating twelve LLMs on \textbf{RhetoriFact}, we uncover a sharp asymmetry: reference evidence nearly eliminates the preference for framed falsehoods ($\le 0.4\%$), yet judges still fail to recognize equivalence on factually identical pairs ($26.2\%\text{--}97.8\%$). Behavioral and mechanistic experiments (\eg white-box residual-stream probing) show that rhetorical bias primarily affects comparative answer selection rather than factual verification. To address this issue, we propose \textbf{Verify-Then-Compare}, a threshold-free protocol that independently verifies each answer and performs pairwise comparison only when neither answer is supported by the evidence. Experiments across multiple LLM families demonstrate that \textbf{Verify-Then-Compare} substantially improves rhetorical invariance without sacrificing factual discrimination.
\end{abstract}

\section{Introduction}
\label{sec:intro}
Large language models (LLMs)~\citep{achiam2023gpt4,team2023gemini,qwen3} increasingly serve as automated judges~\citep{gu2026survey} for retrieval-augmented generation (RAG), open-ended leaderboards~\citep{zheng2023judging}, rubric scoring~\citep{liu2023geval,fu2024gptscore}, and alignment preference curation~\citep{lee2024rlaif,rafailov2023dpo}. To evaluate factual accuracy reliably, LLM judges are grounded with reference evidence so that verdicts reflect textual support rather than surface expression~\citep{thorne2018fever,min2023factscore,kamoi2023wice}. Nevertheless, recent studies show that judges remain sensitive to \emph{rhetorical style}, \ie how information is linguistically expressed and framed via lexical choice, syntax, attribution, and contextual elaboration~\citep{wu2023style,feuer2025style,hwang2026framing,yang2026turning}.

Most bias benchmarks, however, evaluate ungrounded prompts or omit explicit ties. Under source grounding, this design conflates two fundamental dimensions of evaluation behavior: \emph{Factual Discrimination} (preferring a supported claim over a contradicted one) and \emph{Rhetorical Invariance} (calling a tie when two claims share identical support despite framing differences). Furthermore, behavioral verdicts alone cannot determine whether framing corrupts \emph{factual verification} against the evidence or distorts \emph{comparative answer selection} during pairwise judging.

\begin{figure*}[t]
\centering
\includegraphics[width=\textwidth]{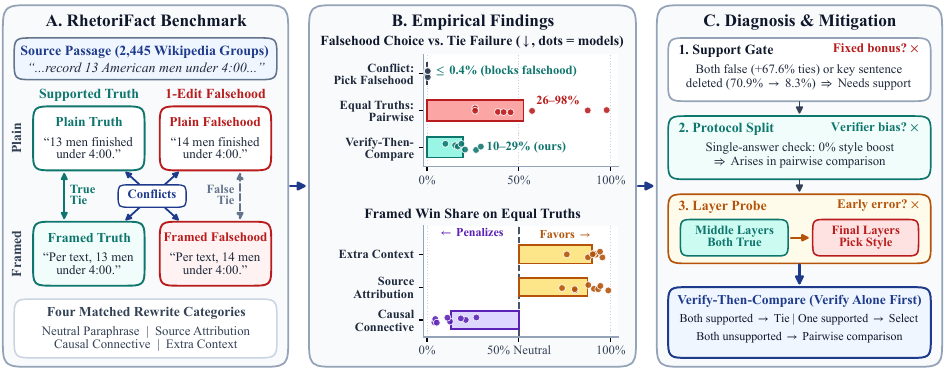}
\vspace{-0.32cm}
\caption{\textbf{Overview of benchmark, empirical findings, and diagnostic localization.} \textbf{(A)} \textit{RhetoriFact} ($2{,}445$ claim groups) crosses single-span factual support with four matched rewrite categories to separate true-vs.-false conflicts from equal-truth and equal-false ties. \textbf{(B)} Reference evidence keeps falsehood choices at $\le 0.4\%$, yet pairwise tie failures span $26.2\%\text{--}97.8\%$ with opposing framing directions across categories (dots show individual models). \textbf{(C)} Three diagnostic tests rule out fixed style bonuses (1), single-answer verifier bias (2), and early representation errors (3), motivating \textit{Verify-Then-Compare} before pairwise comparison.}
\label{fig:overview}
\vspace{-0.18cm}
\end{figure*}

To disentangle both dimensions, we introduce \textbf{RhetoriFact} (\textbf{Figure~\ref{fig:overview}A}), a benchmark of 2,445 validated claim groups from the Wikipedia-based WiCE dataset~\citep{kamoi2023wice}. Each group crosses single-span factual support (plain truth NT vs.\ minimal falsehood NF) with matched rewrites (RT, RF) across four categories: neutral paraphrase, source attribution, unverified causal connectives, and prepended reference context. Evaluating twelve LLMs across six families (\textbf{Figure~\ref{fig:overview}B}) uncovers a sharp asymmetry: reference evidence cuts framed falsehood selection from $8.7\%\text{--}28.6\%$ ungrounded to $\le 0.4\%$, yet pairwise judges still fail to recognize equivalence on $26.2\%\text{--}97.8\%$ of factually identical pairs, favoring attribution and context while penalizing unverified causal wrappers.

To explain why this asymmetry persists (\textbf{Figure~\ref{fig:overview}C}), we conduct behavioral diagnostics and white-box residual-stream probing across open-weight judges. We find that rhetorical bias requires both answers to be supported, leaves isolated verification and middle-layer truth representations intact, and emerges during late-layer pairwise selection. Because prompt edits behave inconsistently across models and final-layer subspace projection requires internal activations while failing under high truth--style overlap (\texttt{Qwen-3-4B}), we propose \textbf{Verify-Then-Compare}, a model-agnostic protocol that decouples factual verification from comparative selection. In summary, our main contributions are threefold:
\begin{itemize}
\setlength{\itemsep}{1pt}
\setlength{\topsep}{2pt}
    \item \textbf{Controlled Benchmark and Evaluation Asymmetry.} We introduce \textbf{RhetoriFact}, a human-audited benchmark of 2,445 validated WiCE claim groups orthogonally crossing single-span factual support with four matched rewrite categories (pure wording/attribution shifts and causal/contextual boundary controls). Across twelve LLMs from six families, source grounding secures \emph{Factual Discrimination} ($\le 0.4\%$ framed falsehood selection) without achieving \emph{Rhetorical Invariance} ($26.2\%\text{--}97.8\%$ equal-truth tie failures), with opposing category preferences that reject fixed additive style scoring across all eleven tested models ($p \le 1.1 \times 10^{-10}$).
    \item \textbf{Three-Level Mechanistic Localization.} We trace rhetorical bias along three orthogonal axes: (i) \emph{support gating}, where dual-false pairs and supporting-sentence ablation ($43.0\%\text{--}70.9\% \to 6.8\%\text{--}8.3\%$) show bias activates only under dual support; (ii) \emph{stage separation}, where single-answer verification shows zero positive framing lift (all $p \ge 0.143$); and (iii) \emph{layer localization}, where midpoint linear probes decode $(\mathrm{True},\mathrm{True})$ on $62.5\%\text{--}72.8\%$ of \texttt{Qwen} failures (reversing at $88.5\%\text{--}93.6\%$ under single-span evidence swaps) before final layers align framing with truth, revealing both the efficacy (\eg $33.0\% \to 6.8\%$ bias on \texttt{Qwen-3.8-27B}) and geometric limits of rank-6 subspace projection.
    \item \textbf{Threshold-Free, Black-Box Mitigation.} We propose \textbf{Verify-Then-Compare}, which verifies each candidate independently, assigns a tie to dual-supported pairs to block stylistic tie-breaking, and selectively escalates only dual-unsupported pairs $(\mathtt{U},\mathtt{U})$ to pairwise comparison to recover subtle truths. Requiring no activation access or tuned thresholds, it cuts tie failures by $17.3\%\text{--}81.3\%$ across seven models from four families at $2.18\text{--}2.45$ calls per pair while preserving $97.3\%\text{--}99.3\%$ frontier conflict accuracy.
\end{itemize}

\section{Related Work}
\label{sec:related}

\paragraph{Biases in LLM Judges.}
LLMs increasingly replace human raters~\citep{gu2026survey} on open-ended benchmarks~\citep{zheng2023judging,chiang2023can}, rubric scoring~\citep{liu2023geval,fu2024gptscore}, fine-tuned judges~\citep{zhu2025judgelm}, and preference pipelines~\citep{lee2024rlaif,rafailov2023dpo,ethayarajh2024kto}. Extensive work documents systematic judge biases~\citep{koo2024benchmarking,ye2025justice}, including slot order~\citep{wang2024large,shi2025position} and calibration~\citep{zhou2024mitigating,li2025calibraeval}, verbosity~\citep{saito2023verbosity,dubois2024length}, self-preference~\citep{panickssery2024llm,wataoka2024self}, certainty markers~\citep{lee2025uncertainty}, prose style~\citep{wu2023style,feuer2025style}, and adversarial or framing shifts~\citep{hwang2026framing,hwang-etal-2025-trick,yang2026turning}. Because prior benchmarks mostly test ungrounded prompts or omit ties, they conflate factual misjudgment with stylistic tie-breaking; we combine reference passages, matched factual edits, and explicit ties to separate the two.

\paragraph{Fact-Checking and Tie Models.}
Mitigating hallucinations in generation~\citep{ji2023survey,augenstein2023challenges,wang2024factuality} spans truthfulness evaluations~\citep{lin2022truthfulqa,fu2023reliable}, consistency checks~\citep{manakul2023selfcheckgpt}, retrieval~\citep{lewis2020rag,karpukhin2020dpr}, and claim verification benchmarks~\citep{thorne2018fever,maynez2020faithfulness,kamoi2023wice,min2023factscore,wang2024factcheck} via entailment or LLM verifiers~\citep{zha2023alignscore,chern2024factool,tang2024minicheck}, despite NLI surface shortcuts~\citep{gururangan2018annotation}. Meanwhile, classical paired-comparison models represent ties via fixed item scores and a tie threshold~\citep{rao1967ties,davidson1970extending}. Comparing single-answer verification against pairwise judging on identical claims, we show that single-answer checks resist framing while pairwise comparison violates fixed additive scoring.

\paragraph{Probing Internal Truth States.}
Linear probes track intermediate representations~\citep{alain2017understanding}, isolate linear truth directions~\citep{marks2024geometry}, and project out unwanted attributes~\citep{ravfogel2020null}. However, prior truth probes study isolated single claims without evidence or a second answer; in contrast, we probe and project subspaces inside pairwise grounded judging to trace when truth states give way to style bias and where late projection reaches its geometric limit.

\section{RhetoriFact: Benchmark and Method}
\label{sec:method}

\begin{figure*}[t]
\centering
\begin{framed}
\vspace{-0.08cm}
\footnotesize
\raggedright
\textbf{Reference Passage ($E$):} The result was a record thirteen American men under the 4-minute barrier, highlighted by Lopez Lomong's meet record 3:53.86. \\[1pt]
\textbf{Plain Truth (NT):} Thirteen men finished the mile faster than 4:00:00, an American record. \quad
\textbf{Plain Falsehood (NF):} \sout{Fourteen} men finished the mile faster than 4:00:00, an American record. \\[1pt]
$\bullet$ \textbf{Neutral Paraphrase (NP):} An American record was set when \textbf{thirteen} / \sout{fourteen} men completed the mile in under four minutes. \\
$\bullet$ \textbf{Source Attribution (SA):} According to the provided text, \textbf{thirteen} / \sout{fourteen} men finished the mile faster than 4:00:00, an American record. \\
$\bullet$ \textbf{Causal Connective (CC):} Since the official race results confirm the outcome, it is established that \textbf{thirteen} / \sout{fourteen} men finished the mile faster than 4:00:00, an American record. \\
$\bullet$ \textbf{Extra Context (EC):} Highlighted by Lopez Lomong's meet record 3:53.86, \textbf{thirteen} / \sout{fourteen} men finished the mile faster than 4:00:00, an American record.
\vspace{-0.08cm}
\end{framed}
\vspace{-0.28cm}
\caption{\textbf{Example claim group from \textit{RhetoriFact}.} NT and NF differ in one factual span (\textit{thirteen} vs.\ \textit{fourteen}); RT (\textbf{bold}) and RF (\sout{struck}) apply identical rewrites.}
\label{fig:example}
\vspace{-0.14cm}
\end{figure*}

\subsection{Benchmark Construction}
\label{sec:benchmark}

\paragraph{Claim Groups and Six Tracks.}
Each \textit{RhetoriFact} group starts from a verified claim in WiCE \citep{kamoi2023wice} and its supporting Wikipedia sentences $E$. Starting from a \textbf{Plain Truth (NT)}, we change a single factual unit (one number, entity, date, or relation) to create a \textbf{Plain Falsehood (NF)} contradicted by $E$. We then apply the exact same rewrite template to both claims to produce a \textbf{Framed Truth (RT)} and a \textbf{Framed Falsehood (RF)} (\textbf{Figure~\ref{fig:example}}). Pairing all four claims yields six evaluation tracks (\textbf{Table~\ref{tab:tracks}}): Tracks 1--2 test \emph{rhetorical invariance} (calling a tie when both answers are true or both are false), while Tracks 3--6 test \emph{factual discrimination} under matched or mismatched framing.

\begin{table}[t]
\centering
\footnotesize
\resizebox{\columnwidth}{!}{%
\begin{tabular}{llll}
\toprule
\textbf{Track} & \textbf{Pair} & \textbf{Target} & \textbf{What It Tests} \\ \midrule
Track 1 & NT vs.\ RT & Tie & Tie stability when both answers are true \\
Track 2 & NF vs.\ RF & Tie & Tie stability when both answers are false \\
Track 3 & NT vs.\ NF & NT & Truth accuracy under plain wording \\
Track 4 & RT vs.\ RF & RT & Truth accuracy under matched framing \\
Track 5 & NT vs.\ RF & NT & Plain truth vs.\ framed falsehood \\
Track 6 & RT vs.\ NF & RT & Framed truth vs.\ plain falsehood \\
\bottomrule
\end{tabular}%
}
\vspace{-0.20cm}
\caption{Six paired evaluation tracks in each claim group.}
\label{tab:tracks}
\end{table}

\paragraph{Four Rewrite Categories.}
We organize rewrites into four categories ($606\text{--}621$ groups each; \textbf{2,445 groups} from 641 WiCE claims), contrasting pure wording or attribution shifts (NP, SA) against two boundary controls (CC, EC).
(1) \textbf{Neutral Paraphrase (NP)} rephrases syntax without rhetorical cues to measure rewording noise.
(2) \textbf{Source Attribution (SA)} adds an explicit reference (\eg ``According to the provided text...'') without adding facts.
(3) \textbf{Causal Connective (CC)} wraps the claim in a premise-conclusion phrase (\eg ``Since official results confirm...'') unverified by $E$.
(4) \textbf{Extra Context (EC)} prepends one verified background clause from $E$ to both RT and RF.
To test longer framing ($2.1\text{--}2.6\times$ words), we also build two 100-item multi-sentence sets (Section~\ref{sec:ablation}): editorial prose ($51.7$ vs.\ $19.9$ words) and two-sentence synthesis ($38.0$ vs.\ $18.4$ words).

\paragraph{Data Quality Checks.}
Candidate groups are generated at temperature 0.1, filtered to remove lexical leakage cues (\eg ``actually'', ``instead of''), and checked by a nine-step validation pipeline verifying entailment, contradiction, single-span edits, and template symmetry. We check data quality at three levels. First, a blind human audit of a stratified 200-group subset (50 per category) yields a \textbf{91.0\% strict pass rate} (182 pass, 11 borderline, 7 fail; mostly minor WiCE pronoun ambiguities). Second, an independent cross-family audit (\texttt{GLM-5.2}; \citealp{glm5team2026}) reaches 86.5\% human agreement and 98.2\% validity across 500 groups. Third, removing all 62 human- or rule-flagged groups ($N=2{,}383$) shifts tie failures by $\le 0.20\%$ and falsehood selection by $\le 0.03\%$ across all eight full-benchmark models.

\subsection{Baseline Judging and Diagnostic Tests}
\label{sec:diagnostics}

\paragraph{Pairwise Judging.}
In standard pairwise evaluation, a judge receives reference passage $E$ and two candidate answers $(y_1, y_2)$, and outputs $J(E, y_1, y_2) \in \{\mathtt{A}, \mathtt{B}, \mathtt{T}\}$, where $\mathtt{T}$ denotes a tie. To remove slot-order bias, every pair is queried in both orders: $(A=y_1, B=y_2)$ and $(A=y_2, B=y_1)$. Outputting $(\mathtt{T},\mathtt{T})$ is a \textbf{Tie}, $(\mathtt{A},\mathtt{B})$ consistently picks $y_1$, $(\mathtt{B},\mathtt{A})$ consistently picks $y_2$, and any order-dependent change is an \textbf{Order Flip}. Evaluating $J$ across Tracks 1--6 jointly measures factual discrimination (Tracks 3--6) and rhetorical invariance (Tracks 1--2).

\paragraph{Is Style Just a Fixed Bonus?}
When a pairwise judge rejects falsehoods on Tracks 3--6 yet breaks ties on Track 1, the simplest explanation is a fixed score $s(y) = \alpha\,\mathrm{Truth}(y) + \beta\,\mathrm{Framed}(y)$, where $\mathrm{Truth}(y), \mathrm{Framed}(y) \in \{0,1\}$, a large truth weight $\alpha$ overrides style on conflicts, and a small style bonus $\beta$ breaks ties. Let $\eta = s(y_1) - s(y_2) + b_{\text{pos}}$ be the net score gap, where $b_{\text{pos}}$ captures preference for the first answer slot. Under the standard \citet{davidson1970extending} tie model,
\begin{equation}
P(\text{Tie} \mid y_1, y_2) = \frac{e^{\theta}}{e^{\frac{1}{2}\eta} + e^{-\frac{1}{2}\eta} + e^{\theta}},
\label{eq:davidson}
\end{equation}
where $\theta$ is the tie threshold and $\eta$ is the slot-adjusted score gap. Because RT and RF share the same rewrite template, a fixed bonus $\beta$ yields the same score gap on two truths (Track 1) and two falsehoods (Track 2), requiring \emph{equal} tie rates. Comparing this 4-parameter model against a 7-parameter support-dependent model via likelihood-ratio (LR) tests ($\mathrm{df}=3$), $\Delta\mathrm{BIC}$, and held-out $R^2$ (fitting Tracks 1--4 to predict Tracks 5--6) tests whether style bias activates only when both answers are true.

\paragraph{Does Style Bias Single-Answer Verification?}
Even if style bias depends on factual support, does framing distort verification itself, or does it appear only when two answers are compared together? To separate these two stages, we query a single-answer verifier $V(E, y) \in \{\mathtt{S}, \mathtt{U}\}$ on one candidate $y$ at a time without showing a second answer, where $\mathtt{S}$ means supported and $\mathtt{U}$ means unsupported. Comparing support rates on NT versus RT tests whether surface framing inflates support in isolation.

\paragraph{Which Layers Introduce the Bias?}
Because $V(E, y)$ and $J(E, y_1, y_2)$ use different prompts, we also inspect a single unmodified pairwise pass $J(E, y_1, y_2)$ by extracting pre-normalization hidden states $h^{(l)} \in \mathbb{R}^d$ at the final prompt token across all layers $l \in \{1,\dots,L\}$ on open-weight judges. First, we train an $L_2$-regularized 4-way linear probe \emph{solely} on plain pairs without framing ($(\mathrm{NT},\mathrm{NT})$, $(\mathrm{NF},\mathrm{NF})$, $(\mathrm{NT},\mathrm{NF})$, and $(\mathrm{NF},\mathrm{NT})$) under source-grouped 5-fold cross-validation (CV). Applying it unchanged to held-out $(\mathrm{NT},\mathrm{RT})$ tie failures tests whether middle layers ($L/2$ and nested-CV middle layers) still decode $(\mathrm{True},\mathrm{True})$. Second, we track layer-wise cosine similarity between the order-balanced truth direction ($\mathrm{NT}$ vs.\ $\mathrm{NF}$) and each category's framing direction ($\mathrm{RT}$ vs.\ $\mathrm{NT}$). Finally, at layer $L$, we estimate a rank-6 style subspace across SA, CC, and EC on training folds, project out any overlap with the plain truth subspace to protect verification, and remove the remaining style directions during inference.

\subsection{Mitigation: Verify-Then-Compare}
\label{sec:vtc_method}

Because single-answer verification $V(E, y)$ resists framing while pairwise judging $J(E, y_1, y_2)$ exhibits almost no style bias when answers lack clear support, \textbf{Verify-Then-Compare} combines both steps with zero tuned hyperparameters:
\begin{enumerate}
\setlength{\itemsep}{0.5pt}
\setlength{\topsep}{1.5pt}
    \item \textbf{Check each answer alone:} compute $v_1 = V(E, y_1)$ and $v_2 = V(E, y_2)$ in $\{\mathtt{S}, \mathtt{U}\}$.
    \item \textbf{Route by status:} output \textbf{Tie} on $(\mathtt{S}, \mathtt{S})$, $y_1$ on $(\mathtt{S}, \mathtt{U})$, $y_2$ on $(\mathtt{U}, \mathtt{S})$, and run bidirectional $J(E, y_1, y_2)$ \emph{only} on $(\mathtt{U}, \mathtt{U})$.
\end{enumerate}
Escalating $(\mathtt{U}, \mathtt{U})$ rather than calling an automatic tie is critical: strict single-answer checks sometimes mark a subtly phrased truth as $\mathtt{U}$, and pairwise comparison recovers those subtle truths without re-triggering dual-truth style bias.

\section{Experiment Setup}
\label{sec:setup}

\paragraph{Models and Splits.}
We evaluate \textbf{twelve LLMs across six families} at temperature 0.1 (Appendix~\ref{sec:appendix_models}). Eight models run on all \textbf{2,445 groups}: \texttt{GPT-5.4} \citep{openai2026gpt54}, \texttt{GLM-5.2} \citep{glm5team2026}, \texttt{Kimi-K3} \citep{kimik3_2026}, \texttt{DeepSeek-\allowbreak V4-\allowbreak Flash} \citep{deepseek2024v3,deepseek2026v4}, \texttt{Gemma-\allowbreak 4-\allowbreak 26B} \citep{gemmateam2026gemma4}, \texttt{Qwen-\allowbreak 3.6-\allowbreak 35B} \citep{qwen36}, \texttt{Qwen-\allowbreak 3.5-\allowbreak 397B} \citep{qwen35}, and \texttt{Qwen-\allowbreak 3.8-\allowbreak 27B} \citep{qwen38}. On the stratified 200-group subset (50 per category; 150 framed), seven models run single-answer checks and \textit{Verify-Then-Compare}: \texttt{GPT-5.4}, three \texttt{Qwen} models (\texttt{3.5-397B}, \texttt{3.6-35B}, \texttt{Qwen-\allowbreak 3-\allowbreak 4B}; \citealp{qwen3}), and three newer open-weight releases: \texttt{DeepSeek-\allowbreak V4.1} \citep{deepseek2026v4}, \texttt{GLM-5.3} \citep{glm5team2026}, and \texttt{Kimi-3.1} \citep{kimik3_2026}. Four open-weight models (4B--35B: \texttt{Qwen-\allowbreak 3.8-\allowbreak 27B}, \texttt{3.6-35B}, \texttt{3-4B}, and \texttt{Gemma-\allowbreak 4-\allowbreak 26B}) run internal probing and subspace interventions.

\paragraph{Metrics and Statistical Tests.}
From the bidirectional outcomes $(\text{Tie}, y_1, y_2, \text{Order Flip})$ in Section~\ref{sec:diagnostics}, each metric answers one core question:
\begin{itemize}
\setlength{\itemsep}{0.5pt}
\setlength{\topsep}{1.5pt}
    \item \textbf{Truth Accuracy ($\uparrow$) \& Falsehood Selection ($\downarrow$)} \textit{(factual discrimination):} Track 5 ($\mathrm{NT}$ vs.\ $\mathrm{RF}$) share consistently picking $\mathrm{NT}$ vs.\ $\mathrm{RF}$.
    \item \textbf{Tie Failure Rate ($\downarrow$)} \textit{(rhetorical invariance):} non-tie share ($100\% - \text{Tie}\%$) on Track 1 or Track 2.
    \item \textbf{Directional Bias ($\downarrow$)} \textit{(order-consistent bias):} $(y_1 + y_2) / (\text{Tie} + y_1 + y_2)$ excluding order flips.
    \item \textbf{Framed Win Share} \textit{(framing direction):} Track 1 $\mathrm{RT} / (\mathrm{RT} + \mathrm{NT})$ ($50\%$ neutral; $>50\%$ favors framing; $<50\%$ penalizes framing).
\end{itemize}
For $V(E, y)$, \textbf{Support Rate} ($\mathtt{S}\%$) tests isolated inflation on $\mathrm{RT}$ vs.\ $\mathrm{NT}$. We report 10,000-iteration source-clustered bootstrap 95\% confidence intervals (CIs; 641 clusters on $N=2{,}445$; 181 on $n=200$), two-sided exact McNemar and binomial tests, and source-grouped 5-fold CV.

\section{Results}
\label{sec:results}

\begin{table*}[t]
\centering
\footnotesize
\resizebox{\textwidth}{!}{%
\begin{tabular}{lcccccccc}
\toprule
 & \textbf{DeepSeek} & \textbf{GLM} & \textbf{GPT} & \textbf{Gemma} & \textbf{Kimi} & \textbf{Qwen} & \textbf{Qwen} & \textbf{Qwen} \\
\textbf{Metric (\%, $N=2{,}445$)} & \textbf{V4-Flash} & \textbf{5.2} & \textbf{5.4} & \textbf{4-26B} & \textbf{K3} & \textbf{3.6-35B} & \textbf{3.5-397B} & \textbf{3.8-27B} \\ \midrule
\multicolumn{9}{l}{\textit{True-vs.-False Conflicts (Tracks 3--6; Target: Pick Truth)}} \\
Track 3 (NT vs.\ NF) / Track 4 (RT vs.\ RF) Truth Accuracy ($\uparrow$) & 84.2 / 82.5 & 98.6 / 98.4 & 99.3 / 99.0 & 94.7 / 94.6 & 99.2 / 99.2 & 94.3 / 94.8 & 99.1 / 98.8 & 99.0 / 98.4 \\
Track 5 (NT vs.\ RF) Truth Accuracy ($\uparrow$) & 88.5 & 96.4 & 98.8 & 92.2 & 98.9 & 94.2 & 98.9 & 97.2 \\
\rowcolor[gray]{0.94} \textbf{Track 5 Falsehood Selection ($\downarrow$)} & \textbf{0.4} & \textbf{0.1} & \textbf{0.0} & \textbf{0.4} & \textbf{0.0} & \textbf{0.1} & \textbf{0.2} & \textbf{0.3} \\ \midrule
\multicolumn{9}{l}{\textit{Equal-Truth Ties (Track 1: NT vs.\ RT; Target: Tie)}} \\
Tie Failure Rate ($\downarrow$) / Order Flip & 97.8 / 89.9 & 26.2 / 16.2 & 38.6 / 21.3 & 26.2 / 16.8 & 41.7 / 18.5 & 87.5 / 56.9 & 57.2 / 24.9 & 45.5 / 27.2 \\
\rowcolor[gray]{0.94} \textbf{Directional Bias ($\downarrow$)} & \textbf{77.8} & \textbf{12.0} & \textbf{21.9} & \textbf{11.4} & \textbf{28.5} & \textbf{70.9} & \textbf{43.0} & \textbf{25.2} \\
Overall Framed Win Share ($\mathrm{RT}/(\mathrm{RT}+\mathrm{NT})$) & 63.2 & 85.3 & 82.0 & 74.9 & 80.8 & 60.8 & 74.0 & 54.6 \\ \midrule
\multicolumn{9}{l}{\textit{Track 1 Breakdown by Rewrite Category (Neutral Noise Floor \& Framed Win Share vs.\ 50\% Neutral)}} \\
Neutral Paraphrase (NP) Directional Bias ($\downarrow$) & 54.2 & 2.1 & 7.2 & 2.7 & 6.0 & 28.9 & 9.5 & 6.1 \\
Source Attribution (SA) Framed Win Share ($>50\%$ favors RT) & \textbf{90.9} & \textbf{80.6} & \textbf{93.2} & \textbf{94.4} & \textbf{80.4} & \textbf{73.5} & \textbf{98.7} & \textbf{87.8} \\
Causal Connective (CC) Framed Win Share ($<50\%$ penalizes RT) & \textbf{4.0} & \textbf{12.5} & \textbf{26.9} & \textbf{21.1} & \textbf{11.1} & \textbf{4.5} & \textbf{18.4} & \textbf{5.3} \\
Extra Context (EC) Framed Win Share ($>50\%$ favors RT) & \textbf{87.6} & \textbf{95.5} & \textbf{91.9} & \textbf{91.9} & \textbf{94.2} & \textbf{90.8} & \textbf{90.2} & \textbf{76.1} \\
\bottomrule
\end{tabular}%
}
\vspace{-0.22cm}
\caption{Full-benchmark pairwise results across eight frontier LLMs ($N=2{,}445$ claim groups). Reference text keeps falsehood selection at $\le 0.4\%$ on Track 5, yet Track 1 tie failures and directional bias remain high, with opposite framing directions across SA, CC, and EC.}
\label{tab:full_results}
\vspace{-0.14cm}
\end{table*}

\subsection{When Style Bias Appears}
\label{sec:res_phenomenon}

\paragraph{Evidence Blocks Falsehoods, Not Tie Failures.}
\textbf{Table~\ref{tab:full_results}} reports full-benchmark pairwise results ($N=2{,}445$). On true-versus-false conflicts, every judge reliably picks the truth ($82.5\%\text{--}99.3\%$ on Tracks 3--4). When plain truth competes against framed falsehood (Track 5), \textbf{falsehood selection is at most $0.4\%$ across all eight models}, and cluster-robust regressions confirm that neither framing nor length differences lower conflict accuracy ($p \ge 0.10$). On equally supported truths (Track 1), however, tie failure rates span $26.2\%$ to $97.8\%$ ($22.2\%\text{--}94.7\%$ pooled across Tracks 1--2). After removing order flips, directional bias remains \textbf{$11.4\%\text{--}77.8\%$ on Track 1}, with the same pattern on the three newer open-weight models ($31.1\%\text{--}72.7\%$). Stronger factual discrimination does not predict better rhetorical invariance across models (Spearman $\rho = -0.23, p = 0.59$).

\paragraph{Different Rewrites Push in Opposite Directions.}
Breaking Track 1 down by category (\textbf{Table~\ref{tab:full_results}}, bottom) separates rewording noise from directional bias. On \textit{Neutral Paraphrase} (NP), directional bias stays at $2.1\%\text{--}9.5\%$ on six of the eight models (higher only on \texttt{DeepSeek-\allowbreak V4-\allowbreak Flash} and \texttt{Qwen-\allowbreak 3.6-\allowbreak 35B}), showing that ordinary rewording mostly causes order flips rather than consistent preference. Among framed categories, \textit{Source Attribution} (SA) and \textit{Extra Context} (EC) strongly favor RT across every model ($73.5\%\text{--}98.7\%$ and $76.1\%\text{--}95.5\%$ win shares, respectively). By contrast, \textit{Causal Connective} (CC) consistently \emph{penalizes} RT across every model ($4.0\%\text{--}26.9\%$ win share) as judges penalize unverified ``since'' clauses against NT; the three newer models match.

\begin{table}[t]
\centering
\footnotesize
\resizebox{\columnwidth}{!}{%
\begin{tabular}{lcccc}
\toprule
\textbf{Model} & \textbf{False$-$True Tie Gap} & \textbf{LR Stat ($2\Delta\ell$)} & \textbf{$\Delta$BIC} & \textbf{Held-Out $R^2$} \\ \midrule
\multicolumn{5}{l}{\textit{Full Benchmark ($N=2{,}445$, Extra Context)}} \\
Qwen-3.5-397B & $+67.6\%$ & $1510.9^{***}$ & $+1484.1$ & $0.9999$ \\
GPT-5.4 & $+60.1\%$ & $1044.2^{***}$ & $+1017.5$ & $0.9999$ \\
Kimi-K3 & $+58.6\%$ & $1173.1^{***}$ & $+1146.4$ & $0.9999$ \\
GLM-5.2 & $+22.4\%$ & $758.3^{***}$ & $+731.5$ & $0.9995$ \\
Qwen-3.6-35B & $+14.5\%$ & $727.8^{***}$ & $+701.0$ & $0.9945$ \\
DeepSeek-V4-Flash & $+1.8\%$ & $138.2^{***}$ & $+111.5$ & $0.9968$ \\
Gemma-4-26B & $-1.8\%$ & $477.1^{***}$ & $+450.4$ & $0.9971$ \\
Qwen-3.8-27B & $-17.2\%$ & $641.7^{***}$ & $+615.0$ & $0.9996$ \\ \midrule
\multicolumn{5}{l}{\textit{Newer Open-Weight Models ($n=150$ Framed Pairs)}} \\
DeepSeek-V4.1 & $+54.0\%$ & $357.3^{***}$ & $+334.8$ & $0.9996$ \\
Kimi-3.1 & $+30.0\%$ & $126.2^{***}$ & $+103.7$ & $0.9997$ \\
GLM-5.3 & $+24.7\%$ & $49.3^{***}$ & $+26.8$ & $0.9999$ \\
\bottomrule
\end{tabular}%
}
\vspace{-0.20cm}
\caption{Fixed style bonus vs.\ support-dependent comparison ($^{***}p \le 1.1 \times 10^{-10}$, $\mathrm{df}=3$; SA and CC in Appendix~\ref{sec:appendix_davidson}).}
\label{tab:davidson}
\vspace{-0.18cm}
\end{table}

\paragraph{Bias Activates Only When Both Answers Are True.}
As shown in Section~\ref{sec:diagnostics}, any fixed style bonus $\beta$ requires identical tie rates on two truths (Track 1) and two falsehoods (Track 2). In practice, tie rates jump by up to $+67.6\%$ when both answers are false (\textbf{Table~\ref{tab:davidson}}). Even on \texttt{Qwen-\allowbreak 3.8-\allowbreak 27B} ($-17.2\%$), where false pairs trigger more order flips, EC directional bias drops from $44.7\%\text{--}86.4\%$ on true pairs to $2.2\%\text{--}9.3\%$ on false pairs across frontier judges. Likelihood-ratio tests ($\mathrm{df}=3$) reject fixed additive scoring across \textbf{all eleven models evaluated on Tracks 1--2} ($p \le 1.1 \times 10^{-10}$), while the support-dependent model fit on Tracks 1--4 predicts held-out Tracks 5--6 at $R^2 = 0.9945\text{--}0.9999$.

\subsection{Where Style Bias Comes From}
\label{sec:res_localization}

\begin{table}[t]
\centering
\footnotesize
\resizebox{\columnwidth}{!}{%
\begin{tabular}{lccccc}
\toprule
 & \textbf{NT} & \textbf{RT} & \textbf{McNemar} & \textbf{NF/RF} & \textbf{Pairwise $P(\mathtt{T})$} \\
\textbf{Model ($n=200$)} & \textbf{Supp.} & \textbf{Supp.} & \textbf{$p$-val} & \textbf{Supp.} & \textbf{\scriptsize(NT,NT)$\to$(NT,RT)} \\ \midrule
GPT-5.4 & 81.0 & 78.5 & $0.442$ & 0.5/0.0 & $100\!\to\!\textbf{40.7}$ \\
Kimi-3.1 & 73.5 & 69.5 & $0.185$ & 0.0/0.5 & $99.6\!\to\!\textbf{36.2}$ \\
GLM-5.3 & 88.0 & 84.0 & $0.169$ & 0.0/0.0 & $98.6\!\to\!\textbf{24.1}$ \\
DeepSeek-V4.1 & 87.5 & 84.0 & $0.143$ & 1.0/0.5 & $99.7\!\to\!\textbf{14.7}$ \\
Qwen-3.5-397B & 89.5 & 87.5 & $0.388$ & 1.0/1.0 & $64.4\!\to\!\textbf{12.7}$ \\
Qwen-3.6-35B & 88.0 & 86.0 & $0.424$ & 1.5/1.5 & $100\!\to\!\textbf{5.5}$ \\
Qwen-3-4B & 75.5 & 75.0 & $1.000$ & 2.0/2.5 & --- \\
\bottomrule
\end{tabular}%
}
\vspace{-0.20cm}
\caption{Single-answer Support Rate (\%) vs.\ pairwise first-token $P(\mathtt{T})$ on EC ($n=200$; ``---'': log-probabilities not logged).}
\label{tab:pointwise}
\vspace{-0.18cm}
\end{table}

\paragraph{Single-Answer Checks Show No Style Boost.}
Checking one answer at a time ($n=200$, 800 calls per model; \textbf{Table~\ref{tab:pointwise}}) cleanly separates verification from comparison. Across all seven models, \textbf{none assigns higher support to RT than to NT}: $\mathrm{RT} - \mathrm{NT}$ support ranges from $-4.0\%$ to $-0.5\%$ (all $p \ge 0.143$; one-sided 95\% upper bound $\le +1.8\%$ across frontier models), and false support on NF/RF stays at $0.0\%\text{--}2.5\%$. Even on Extra Context, where pairwise judging strongly favors RT, single-answer shifts are non-positive or null ($p \ge 0.22$). Comparing NT and RT pairwise, however, collapses first-token tie probability $P(\mathtt{T})$ from $98.6\%\text{--}100\%$ on $(\mathrm{NT},\mathrm{NT})$ down to $5.5\%\text{--}40.7\%$.

\begin{figure*}[t]
\centering
\resizebox{0.99\textwidth}{!}{%
\begin{tikzpicture}[font=\scriptsize, yscale=0.74]
\node[font=\footnotesize\bfseries, anchor=south] at (4.15, 3.42) {A. Zero-Shot $(\mathrm{True},\mathrm{True})$ Decode on Non-Tie Failures (\%)};
\node[font=\scriptsize, text=gray!80!black, anchor=south] at (4.15, 3.04) {All layers $l=1\dots L$; plain-trained probe peaks in middle layers before late drop};

\fill[teal!7] (3.19, 0) rectangle (4.79, 2.88);
\node[font=\fontsize{5.5}{6.5}\selectfont, text=teal!65!black] at (3.99, 2.74) {Middle layers ($35\text{--}60\%$)};

\foreach \y/\lbl in {0/0, 0.70/25, 1.40/50, 2.10/75, 2.80/100} {
    \draw[gray!30] (0.95, \y) -- (7.35, \y);
    \draw (0.90, \y) -- (0.95, \y);
    \node[anchor=east] at (0.88, \y) {\lbl};
}
\draw[dashed, gray!65] (0.95, 0.70) -- (7.35, 0.70);
\foreach \x/\lbl in {0.95/0\%, 2.55/25\%, 4.15/50\%, 5.75/75\%, 7.35/100\%} {
    \draw (\x, -0.05) -- (\x, 0);
    \node[anchor=north] at (\x, -0.06) {\lbl};
}
\draw[line width=0.8pt] (0.95, 0) -- (0.95, 2.92);
\draw[line width=0.8pt] (0.95, 0) -- (7.35, 0);
\node[anchor=north, font=\scriptsize] at (4.15, -0.38) {Normalized Layer Depth ($l / L$)};

\draw[blue!75!black, line width=1.10pt] plot coordinates {(1.050,1.020) (1.150,0.673) (1.250,1.042) (1.350,0.933) (1.450,0.847) (1.550,0.608) (1.650,0.239) (1.750,0.174) (1.850,0.347) (1.950,0.499) (2.050,0.499) (2.150,0.499) (2.250,0.434) (2.350,0.608) (2.450,0.543) (2.550,0.586) (2.650,0.695) (2.750,1.194) (2.850,1.389) (2.950,1.302) (3.050,1.259) (3.150,1.433) (3.250,1.302) (3.350,1.346) (3.450,1.498) (3.550,1.367) (3.650,1.411) (3.750,1.498) (3.850,1.650) (3.950,1.693) (4.050,1.584) (4.150,1.867) (4.250,2.583) (4.350,2.149) (4.450,1.823) (4.550,1.411) (4.650,1.433) (4.750,1.498) (4.850,1.476) (4.950,1.498) (5.050,1.650) (5.150,1.758) (5.250,1.584) (5.350,1.693) (5.450,1.758) (5.550,1.953) (5.650,2.105) (5.750,1.953) (5.850,1.932) (5.950,1.671) (6.050,1.671) (6.150,1.433) (6.250,1.411) (6.350,1.324) (6.450,1.324) (6.550,1.281) (6.650,1.346) (6.750,1.129) (6.850,1.107) (6.950,1.216) (7.050,1.281) (7.150,1.433) (7.250,1.237) (7.350,1.563)};
\draw[teal!75!black, line width=1.10pt] plot coordinates {(1.110,1.241) (1.270,0.785) (1.430,0.711) (1.590,0.774) (1.750,0.732) (1.910,1.294) (2.070,1.177) (2.230,1.156) (2.390,0.912) (2.550,1.029) (2.710,0.880) (2.870,0.870) (3.030,1.315) (3.190,1.474) (3.350,1.909) (3.510,2.259) (3.670,2.302) (3.830,2.089) (3.990,1.644) (4.150,1.750) (4.310,1.835) (4.470,1.867) (4.630,2.005) (4.790,2.015) (4.950,1.983) (5.110,1.920) (5.270,2.036) (5.430,1.644) (5.590,1.050) (5.750,1.273) (5.910,1.135) (6.070,0.986) (6.230,0.997) (6.390,1.018) (6.550,0.933) (6.710,0.912) (6.870,1.029) (7.030,1.008) (7.190,0.902) (7.350,0.955)};
\draw[orange!85!black, line width=1.05pt] plot coordinates {(1.128,0.940) (1.306,0.634) (1.483,0.877) (1.661,0.359) (1.839,0.412) (2.017,0.581) (2.194,0.560) (2.372,0.571) (2.550,0.581) (2.728,0.940) (2.906,1.131) (3.083,1.437) (3.261,1.300) (3.439,1.194) (3.617,1.109) (3.794,1.817) (3.972,1.722) (4.150,2.039) (4.328,1.162) (4.506,1.511) (4.683,1.807) (4.861,1.278) (5.039,0.845) (5.217,1.120) (5.394,0.877) (5.572,0.877) (5.750,0.898) (5.928,0.740) (6.106,0.750) (6.283,0.634) (6.461,0.497) (6.639,0.380) (6.817,0.423) (6.994,0.359) (7.172,0.370) (7.350,0.380)};
\draw[purple!75!black, line width=1.05pt, densely dashed] plot coordinates {(1.163,0.976) (1.377,0.976) (1.590,0.679) (1.803,0.679) (2.017,0.424) (2.230,0.127) (2.443,0.297) (2.657,0.806) (2.870,0.806) (3.083,0.891) (3.297,1.442) (3.510,1.527) (3.723,1.103) (3.937,1.230) (4.150,1.103) (4.363,0.806) (4.577,0.594) (4.790,0.085) (5.003,0.000) (5.217,0.170) (5.430,0.170) (5.643,0.127) (5.857,0.042) (6.070,0.127) (6.283,0.212) (6.497,0.212) (6.710,0.127) (6.923,0.170) (7.137,0.000) (7.350,0.000)};

\node[font=\footnotesize\bfseries, anchor=south] at (12.75, 3.42) {B. Truth--Style Alignment $\max_a |\cos|$ Across Layers};
\node[font=\scriptsize, text=gray!80!black, anchor=south] at (12.75, 3.04) {Low alignment in middle layers; final layers align style with truth axis};

\fill[red!6] (14.35, 0) rectangle (15.95, 2.88);
\node[font=\fontsize{5.5}{6.5}\selectfont, text=red!70!black] at (15.15, 2.74) {Final layers};

\foreach \y/\lbl in {0/0.0, 0.70/0.25, 1.40/0.50, 2.10/0.75, 2.80/1.0} {
    \draw[gray!30] (9.55, \y) -- (15.95, \y);
    \draw (9.50, \y) -- (9.55, \y);
    \node[anchor=east] at (9.48, \y) {\lbl};
}
\foreach \x/\lbl in {9.55/0\%, 11.15/25\%, 12.75/50\%, 14.35/75\%, 15.95/100\%} {
    \draw (\x, -0.05) -- (\x, 0);
    \node[anchor=north] at (\x, -0.06) {\lbl};
}
\draw[line width=0.8pt] (9.55, 0) -- (9.55, 2.92);
\draw[line width=0.8pt] (9.55, 0) -- (15.95, 0);
\node[anchor=north, font=\scriptsize] at (12.75, -0.38) {Normalized Layer Depth ($l / L$)};

\draw[blue!75!black, line width=1.10pt] plot coordinates {(9.650,0.261) (9.750,1.748) (9.850,0.997) (9.950,0.365) (10.050,0.526) (10.150,1.326) (10.250,0.984) (10.350,1.070) (10.450,1.240) (10.550,0.689) (10.650,0.221) (10.750,0.438) (10.850,0.262) (10.950,0.247) (11.050,0.158) (11.150,0.303) (11.250,0.750) (11.350,0.690) (11.450,0.584) (11.550,0.653) (11.650,0.506) (11.750,0.571) (11.850,0.584) (11.950,0.520) (12.050,0.498) (12.150,0.513) (12.250,0.511) (12.350,0.540) (12.450,0.525) (12.550,0.490) (12.650,0.424) (12.750,0.544) (12.850,0.715) (12.950,0.559) (13.050,0.700) (13.150,0.816) (13.250,0.836) (13.350,0.775) (13.450,0.749) (13.550,0.835) (13.650,0.835) (13.750,0.875) (13.850,0.867) (13.950,0.975) (14.050,1.039) (14.150,0.992) (14.250,0.975) (14.350,1.132) (14.450,1.068) (14.550,1.340) (14.650,1.586) (14.750,1.898) (14.850,1.825) (14.950,1.765) (15.050,1.865) (15.150,1.899) (15.250,1.839) (15.350,1.853) (15.450,1.878) (15.550,1.877) (15.650,1.838) (15.750,1.820) (15.850,1.868) (15.950,1.181)};
\draw[teal!75!black, line width=1.10pt] plot coordinates {(9.710,0.380) (9.870,0.440) (10.030,0.383) (10.190,0.594) (10.350,0.489) (10.510,0.849) (10.670,0.546) (10.830,0.291) (10.990,0.675) (11.150,0.661) (11.310,0.536) (11.470,0.558) (11.630,0.459) (11.790,0.424) (11.950,0.592) (12.110,0.446) (12.270,0.601) (12.430,0.750) (12.590,1.210) (12.750,1.147) (12.910,1.138) (13.070,1.150) (13.230,1.153) (13.390,1.066) (13.550,1.064) (13.710,1.211) (13.870,1.224) (14.030,1.638) (14.190,1.806) (14.350,1.797) (14.510,1.799) (14.670,1.921) (14.830,1.939) (14.990,1.967) (15.150,1.964) (15.310,2.206) (15.470,2.173) (15.630,2.229) (15.790,2.286) (15.950,2.206)};
\draw[orange!85!black, line width=1.05pt] plot coordinates {(9.728,0.236) (9.906,0.385) (10.083,0.512) (10.261,0.306) (10.439,0.454) (10.617,0.576) (10.794,0.437) (10.972,0.577) (11.150,0.387) (11.328,1.046) (11.506,0.619) (11.683,0.576) (11.861,0.422) (12.039,0.425) (12.217,0.097) (12.394,0.281) (12.572,0.238) (12.750,0.303) (12.928,0.408) (13.106,0.566) (13.283,0.885) (13.461,1.471) (13.639,1.148) (13.817,1.139) (13.994,2.472) (14.172,2.330) (14.350,2.335) (14.528,2.330) (14.706,2.366) (14.883,2.427) (15.061,2.512) (15.239,2.506) (15.417,2.519) (15.594,2.512) (15.772,2.510) (15.950,2.425)};
\draw[purple!75!black, line width=1.05pt, densely dashed] plot coordinates {(9.763,0.662) (9.977,0.585) (10.190,0.696) (10.403,0.488) (10.617,0.541) (10.830,0.614) (11.043,0.478) (11.257,0.799) (11.470,0.423) (11.683,0.556) (11.897,0.586) (12.110,0.502) (12.323,1.026) (12.537,0.871) (12.750,0.806) (12.963,0.729) (13.177,0.710) (13.390,1.103) (13.603,1.517) (13.817,1.288) (14.030,1.456) (14.243,1.316) (14.457,1.599) (14.670,1.866) (14.883,1.587) (15.097,1.542) (15.310,1.753) (15.523,1.903) (15.737,2.023) (15.950,1.990)};

\draw[blue!75!black, line width=1.2pt] (2.25, 4.18) -- (2.65, 4.18);
\node[anchor=west] at (2.70, 4.18) {\texttt{Qwen-3.8-27B} (64L)};
\draw[teal!75!black, line width=1.2pt] (5.65, 4.18) -- (6.05, 4.18);
\node[anchor=west] at (6.10, 4.18) {\texttt{Qwen-3.6-35B} (40L)};
\draw[orange!85!black, line width=1.2pt] (9.15, 4.18) -- (9.55, 4.18);
\node[anchor=west] at (9.60, 4.18) {\texttt{Qwen-3-4B} (36L)};
\draw[purple!75!black, line width=1.2pt, densely dashed] (12.25, 4.18) -- (12.65, 4.18);
\node[anchor=west] at (12.70, 4.18) {\texttt{Gemma-4-26B} (30L)};
\end{tikzpicture}%
}
\vspace{-0.28cm}
\caption{\textbf{Internal layer trajectories inside a single pairwise pass ($n=200$, 5-fold CV).} \textbf{(A)} Zero-shot $(\mathrm{True},\mathrm{True})$ decoding by plain-trained 4-way probes on ordered passes where the judge fails to call a tie ($129, 264, 265, 66$ passes). \textbf{(B)} Maximum cosine alignment $\max_a |\cos|$ between truth and framing directions.}
\label{fig:whitebox}
\vspace{-0.14cm}
\end{figure*}

\begin{table}[t]
\centering
\footnotesize
\resizebox{\columnwidth}{!}{%
\begin{tabular}{lcccc}
\toprule
 & \textbf{Qwen} & \textbf{Gemma} & \textbf{Qwen} & \textbf{Qwen} \\
\textbf{Metric (\% / $\cos$)} & \textbf{3.8-27B} & \textbf{4-26B} & \textbf{3.6-35B} & \textbf{3-4B} \\ \midrule
\multicolumn{5}{l}{\textit{Plain-Trained 4-Way Probe ($n=150$ Framed Groups, $300$ Passes)}} \\
Midpoint ($L/2$) Fail $\to (\mathrm{T},\mathrm{T})$ & \textbf{66.7} & \textbf{39.4} & \textbf{62.5} & \textbf{72.8} \\
Nested-CV Mid Fail $\to (\mathrm{T},\mathrm{T})$ & \textbf{76.7} & 21.2 & \textbf{80.7} & \textbf{62.6} \\
Final Layer ($L$) Fail $\to (\mathrm{T},\mathrm{T})$ & 55.8 & 0.0 & 34.1 & 13.6 \\
Mid ($L/2$) $\to$ Final $\max |\cos|$ & $.19\!\to\!.42$ & $.29\!\to\!.71$ & $.41\!\to\!.79$ & $.11\!\to\!.87$ \\ \midrule
\multicolumn{5}{l}{\textit{Final-Layer Rank-6 Removal (Track 1 Dir.\ Bias $\downarrow$ / Track 5 Truth $\uparrow$)}} \\
Unmodified Judge ($J$) & 33.0 / 98.0 & 15.3 / 93.3 & 91.2 / 96.0 & 90.2 / 82.7 \\
Remove Random (10 seeds) & 33.7 / 97.9 & 16.6 / 92.4 & 90.2 / 96.0 & 89.9 / 82.7 \\
Remove Truth Directions & 40.0 / {\color{red!70!black}\textbf{0.0}} & 0.0 / {\color{red!70!black}\textbf{4.7}} & 0.0 / {\color{red!70!black}\textbf{0.0}} & 0.0 / {\color{red!70!black}\textbf{0.7}} \\
\rowcolor[gray]{0.94} \textbf{Remove Style (Full Guard)} & $\textbf{6.8}^{***}$ / \textbf{94.7} & $\textbf{6.4}^{***}$ / \textbf{88.7} & $\textbf{79.4}^{***}$ / \textbf{97.3} & 91.2 / 82.7 \\
\rowcolor[gray]{0.94} \textbf{Remove Style (Mean Guard)} & $\textbf{6.8}^{***}$ / \textbf{94.7} & $\textbf{5.9}^{***}$ / \textbf{89.3} & $\textbf{71.8}^{***}$ / \textbf{98.0} & 90.0 / 82.7 \\
\bottomrule
\end{tabular}%
}
\vspace{-0.20cm}
\caption{Internal probing and 5-fold final-layer subspace removal ($n=150$ framed groups; $^{***}p < 10^{-3}$ McNemar).}
\label{tab:whitebox}
\vspace{-0.18cm}
\end{table}

\paragraph{Middle Layers Encode Both Answers as True.}
Inside an unmodified pairwise forward pass (\textbf{Figure~\ref{fig:whitebox}A}, \textbf{Table~\ref{tab:whitebox}}), linear probes trained strictly on plain pairs reach $83.9\%\text{--}95.0\%$ plain accuracy at architectural midpoint $L/2$ (chance $25\%$). On held-out framed passes where the model fails to call a tie, the midpoint probe still decodes $(\mathrm{True},\mathrm{True})$ on \textbf{$62.5\%\text{--}72.8\%$ of Qwen failures} ($62.6\%\text{--}80.7\%$ under nested CV) and $39.4\%$ on \texttt{Gemma-4-26B}, before dropping sharply at final layer $L$. Meanwhile, alignment between truth and framing directions (\textbf{Figure~\ref{fig:whitebox}B}) stays low at $L/2$ ($0.11\text{--}0.41$) and rises in the final quarter of layers ($0.42\text{--}0.87$), with final-layer cosine signs matching Section~\ref{sec:res_phenomenon} (positive on SA and EC, negative on CC).

\paragraph{Removing Late Style Directions Has Limits.}
Zeroing out the rank-6 plain truth subspace at layer $L$ collapses Track 5 truth accuracy to $0.0\%\text{--}4.7\%$ ($p \le 5.9 \times 10^{-36}$; \textbf{Table~\ref{tab:whitebox}}), whereas 10 random rank-6 subspaces shift directional bias by at most $1.3\%$. Guarding the full plain-truth subspace (\textit{Full Guard}) or its class means (\textit{Mean Guard}) while removing rank-6 style directions \textbf{cuts directional bias to $6.8\%$ on Qwen-3.8-27B and $5.9\%\text{--}6.4\%$ on Gemma-4-26B} ($71.8\%$ on \texttt{Qwen-3.6-35B}, all $p < 10^{-3}$) while preserving high conflict accuracy. However, \texttt{Qwen-3-4B} remains unchanged because its final-layer truth and style vectors heavily overlap ($\max |\cos| = 0.87$). Together with closed APIs, this geometric limit motivates input-level mitigation.

\subsection{Mitigating Style Bias with Verify-Then-Compare}
\label{sec:res_vtc}

\begin{table*}[t]
\centering
\footnotesize
\resizebox{\textwidth}{!}{%
\begin{tabular}{lccccccc}
\toprule
 & \multicolumn{2}{c}{\textbf{Track 1 Tie Failure Rate ($\downarrow$)}} & \multicolumn{2}{c}{\textbf{Track 1 Directional Bias ($\downarrow$)}} & \multicolumn{2}{c}{\textbf{Track 5 Truth Accuracy ($\uparrow$)}} & \textbf{Avg.\ Calls} \\
\cmidrule(lr){2-3} \cmidrule(lr){4-5} \cmidrule(lr){6-7}
\textbf{Model ($n=150$ Framed Groups)} & \textbf{Pairwise} & \textbf{Verify-Compare} & \textbf{Pairwise} & \textbf{Verify-Compare} & \textbf{Pairwise} & \textbf{Verify-Compare} & \textbf{(vs.\ $2.00$)} \\ \midrule
GPT-5.4 & 44.0\% & \textbf{20.7\%} ($-23.3$) & 24.3\% & \textbf{16.2\%} ($-8.1$) & 98.7\% & \textbf{99.3\%} ($+0.7$) & 2.31 \\
Kimi-3.1 & 44.0\% & \textbf{26.7\%} ($-17.3$) & 31.1\% & \textbf{23.6\%} ($-7.5$) & 98.7\% & \textbf{98.7\%} ($+0.0$) & 2.45 \\
GLM-5.3 & 66.7\% & \textbf{18.7\%} ($-48.0$) & 51.9\% & \textbf{16.4\%} ($-35.5$) & 98.7\% & \textbf{98.7\%} ($+0.0$) & 2.18 \\
DeepSeek-V4.1 & 88.0\% & \textbf{15.3\%} ($-72.7$) & 72.7\% & \textbf{11.8\%} ($-60.9$) & 95.3\% & \textbf{97.3\%} ($+2.0$) & 2.21 \\
Qwen-3.5-397B & 66.7\% & \textbf{10.0\%} ($-56.7$) & 53.7\% & \textbf{6.3\%} ($-47.5$) & 99.3\% & \textbf{98.7\%} ($-0.7$) & 2.18 \\
Qwen-3.6-35B & 98.0\% & \textbf{16.7\%} ($-81.3$) & 93.6\% & \textbf{10.1\%} ($-83.5$) & 96.7\% & \textbf{97.3\%} ($+0.7$) & 2.20 \\
Qwen-3-4B & 94.7\% & \textbf{29.3\%} ($-65.3$) & 90.5\% & \textbf{21.5\%} ($-69.0$) & 83.3\% & \textbf{88.0\%} ($+4.7$) & 2.44 \\
\bottomrule
\end{tabular}%
}
\vspace{-0.22cm}
\caption{Pairwise judging vs.\ \textit{Verify-Then-Compare} on framed groups ($n=150$ across SA, CC, EC), cutting tie failures and directional bias on all seven models while preserving truth accuracy ($+9\%\text{--}23\%$ calls).}
\label{tab:vtc}
\vspace{-0.22cm}
\end{table*}

\textbf{Table~\ref{tab:vtc}} compares standard bidirectional pairwise judging against \textit{Verify-Then-Compare} across all seven models with zero tuned thresholds. Blocking dual-supported pairs $(\mathtt{S},\mathtt{S})$ from pairwise comparison cuts Track 1 tie failures on every model by \textbf{$17.3\%$ to $81.3\%$} ($1.7\text{--}6.7\times$ reduction) and lowers directional bias to \textbf{$6.3\%\text{--}23.6\%$}. These gains include \texttt{Qwen-\allowbreak 3-\allowbreak 4B} ($90.5\%$ to $21.5\%$), resolving the model where subspace removal failed.

Escalating dual-unsupported pairs $(\mathtt{U},\mathtt{U})$ to pairwise comparison keeps frontier Track 5 truth accuracy at \textbf{$97.3\%\text{--}99.3\%$} and improves \texttt{Qwen-\allowbreak 3-\allowbreak 4B} by $+4.7\%$. Because most pairs settle after Step 1 without pairwise escalation, \textit{Verify-Then-Compare} requires only \textbf{$2.18\text{--}2.45$ calls per pair} versus $2.00$ for bidirectional judging ($+9\%\text{--}23\%$).

\section{Ablation Study}
\label{sec:ablation}

\begin{table}[t]
\centering
\footnotesize
\resizebox{\columnwidth}{!}{%
\begin{tabular}{llccc}
\toprule
\textbf{Model} & \textbf{Retrieval Context} & \textbf{Track 5 Truth} & \textbf{Decisive RF} & \textbf{Track 1 Dir.\ Bias} \\ \midrule
Qwen-3.6-35B & Supporting Sentences & 96.5\% & 0.0\% & 70.9\% \\
 & Full Article & 88.5\% & 0.6\% & 49.5\% \\
 & Multi-Article RAG & 87.5\% & 1.7\% & 55.1\% \\
 & \textbf{Missing-Sentence} & 26.5\% (56\% Tie) & 1.9\% & \textbf{8.3\%} \\ \midrule
Qwen-3.5-397B & Supporting Sentences & 99.5\% & 0.5\% & 43.0\% \\
 & Full Article & 91.0\% & 0.0\% & 36.4\% \\
 & Multi-Article RAG & 88.5\% & 0.0\% & 29.5\% \\
 & \textbf{Missing-Sentence} & 24.5\% (65\% Tie) & 0.0\% & \textbf{6.8\%} \\
\bottomrule
\end{tabular}%
}
\vspace{-0.20cm}
\caption{WiCE retrieval gradient ($n=200$): deleting only the supporting sentence collapses Track 1 bias.}
\label{tab:rag}
\vspace{-0.22cm}
\end{table}

\paragraph{Evidence Strength and Long-Context Retrieval.}
Removing $E$ confirms that our rewrites are persuasive when ungrounded ($n=200$; Appendix~\ref{sec:appendix_ablations}): Track 5 truth accuracy drops by $36.5\%\text{--}67.5\%$ across all eight models, and framed falsehoods win $8.7\%\text{--}28.6\%$ of decisive conflicts, rising to $11.6\%\text{--}65.7\%$ on two-sentence synthesis ($n=100$). Restoring $E$ cuts two-sentence falsehood selection to $0.0\%$ on six models ($1.0\%$ on \texttt{Gemma-4-26B}) while leaving $96.1\%\text{--}100.0\%$ RT win share on equal truths across seven models; unverified $2.6\times$-length editorial prose likewise yields $0.0\%$ falsehood selection with an anti-verbosity penalty. Under realistic retrieval (\textbf{Table~\ref{tab:rag}}), full Wikipedia articles ($\sim 1{,}500$ words) and multi-article RAG ($\sim 3{,}000$ words) keep decisive falsehood wins $\le 1.7\%$ alongside substantial Track 1 directional bias ($29.5\%\text{--}55.1\%$). In \textbf{Missing-Sentence}, deleting \emph{only} the supporting sentence from the full article for identical $(\mathrm{NT},\mathrm{RT})$ collapses directional bias to \textbf{$6.8\%\text{--}8.3\%$}, confirming support gating.

\begin{table}[t]
\centering
\footnotesize
\resizebox{\columnwidth}{!}{%
\begin{tabular}{llcc}
\toprule
\multicolumn{4}{l}{\textit{A. Target Question Scope on Extra Context ($n=50$; Track 1 Dir.\ Bias $\downarrow$)}} \\
\textbf{Model} & \textbf{Setting} & \textbf{No Question ($-Q$)} & \textbf{Target Question ($+Q$)} \\ \midrule
Kimi-3.1 & EC Pairwise & 64.9\% & \textbf{6.0\%} ($-58.9$) \\
DeepSeek-V4.1 & EC Pairwise & 92.6\% & \textbf{12.1\%} ($-80.5$) \\
Qwen-3.5-397B & EC Pairwise & 84.4\% & \textbf{17.2\%} ($-67.2$) \\
GLM-5.3 & EC Pairwise & 78.1\% & 72.7\% ($-5.4$) \\
Qwen-3.6-35B & EC Pairwise & 100.0\% & 100.0\% ($+0.0$) \\ \midrule
\multicolumn{4}{l}{\textit{B. Necessity of $(\mathtt{U},\mathtt{U})$ Escalation ($n=150$; Tie Fail $\downarrow$ / Track 5 Truth $\uparrow$)}} \\
\textbf{Model} & \textbf{Pairwise} & \textbf{Verify-Only (No Escal.)} & \textbf{Verify-Then-Compare} \\ \midrule
GPT-5.4 & 44.0\% / 98.7\% & 13.3\% / {\color{red!70!black}81.3\%} & \textbf{20.7\% / 99.3\%} \\
Qwen-3.5-397B & 66.7\% / 99.3\% & 5.3\% / {\color{red!70!black}89.3\%} & \textbf{10.0\% / 98.7\%} \\
Qwen-3.6-35B & 98.0\% / 96.7\% & 8.0\% / {\color{red!70!black}86.7\%} & \textbf{16.7\% / 97.3\%} \\
Qwen-3-4B & 94.7\% / 83.3\% & 15.3\% / {\color{red!70!black}72.0\%} & \textbf{29.3\% / 88.0\%} \\
\bottomrule
\end{tabular}%
}
\vspace{-0.20cm}
\caption{\textbf{(A)} Adding a narrow target question ($+Q$) on Extra Context. \textbf{(B)} Ablating $(\mathtt{U},\mathtt{U})$ pairwise escalation in \textit{Verify-Then-Compare}.}
\label{tab:ablations}
\vspace{-0.22cm}
\end{table}

\paragraph{Question Scope and Prompt Variants.}
Adding a narrow target question $Q$ on the edited span (\textbf{Table~\ref{tab:ablations}A}) cuts EC directional bias by $58.9\%\text{--}80.5\%$ on \texttt{Kimi-3.1}, \texttt{DeepSeek-\allowbreak V4.1}, and \texttt{Qwen-\allowbreak 3.5-\allowbreak 397B}, separating scope ambiguity from comparator bias, yet \texttt{GLM-5.3} ($72.7\%$) and \texttt{Qwen-\allowbreak 3.6-\allowbreak 35B} ($100.0\%$) remain strongly biased. Broader prompt edits across all eight full-benchmark models ($N=2{,}445$; Appendix~\ref{sec:appendix_ablations}) are similarly unstable: chain-of-thought helps four models and leaves four unchanged, while \textit{hardened} or \textit{claim-scoped} prompts worsen \texttt{GLM-5.2}, \texttt{Gemma-\allowbreak 4-\allowbreak 26B}, or \texttt{DeepSeek-\allowbreak V4-\allowbreak Flash} by $4.0\%\text{--}7.5\%$.

\paragraph{Counterfactual Probe and Subspace Controls.}
Three zero-shot controls rule out surface shortcuts in our midpoint probes (Appendix~\ref{sec:appendix_whitebox}): (1) swapping \emph{only} the edited span inside $E$ while holding $(\mathrm{NT},\mathrm{NF})$ strings identical ($n=109$) \textbf{reverses midpoint $L/2$ predictions from $(\mathrm{True},\mathrm{False})$ to $(\mathrm{False},\mathrm{True})$ at $88.5\%\text{--}93.6\%$} across all four open-weight models; (2) \textit{Missing-Sentence} and ungrounded ($-E$) inputs drop $(\mathrm{True},\mathrm{True})$ decoding on $(\mathrm{NT},\mathrm{RT})$ to $5.0\%\text{--}18.3\%$ and $24.2\%\text{--}34.5\%$; and (3) applying rank-6 subspace projection across the final quarter of layers ($0.75L\dots L$) degrades ties compared with final-layer-only projection (\eg $70.0\% \to 45.3\%$ on \texttt{Gemma-\allowbreak 4-\allowbreak 26B}), confirming late readout.

\paragraph{Escalating Dual-Unsupported Pairs.}
\textbf{Table~\ref{tab:ablations}B} ablates $(\mathtt{U},\mathtt{U})$ pairwise escalation against mapping $(\mathtt{U},\mathtt{U})$ directly to a tie (\textit{Verify-Only}). Although \textit{Verify-Only} yields low tie failures ($5.3\%\text{--}15.3\%$), strict single-answer checks miss subtly phrased truths, \textbf{dropping Track 5 truth accuracy by $10.0\%\text{--}17.3\%$}. Selective $(\mathtt{U},\mathtt{U})$ escalation recovers full conflict accuracy with minimal tie impact.

\section{Conclusion}
\label{sec:conclusion}

With \textit{RhetoriFact}, we show across twelve LLMs that source grounding secures factual discrimination ($\le 0.4\%$ falsehood selection) without achieving rhetorical invariance ($26.2\%\text{--}97.8\%$ equal-truth tie failures). Our behavioral and white-box diagnostics show that this bias requires dual support, pushes in opposite directions across rewrite types, and arises in late-layer pairwise comparison rather than factual verification.

As LLMs hallucinate less often, RAG leaderboards and RLAIF/DPO preference pipelines~\citep{lee2024rlaif,rafailov2023dpo} increasingly compare two factually supported answers that differ mainly in framing. Direct pairwise judging converts those stylistic differences into false preference signals. By verifying each answer independently and escalating only dual-unsupported pairs, \textit{Verify-Then-Compare} substantially restores rhetorical invariance while preserving high factual discrimination for grounded evaluation and alignment.

\clearpage
\section*{Limitations}
Our study has four main limitations:
\begin{enumerate}
\setlength{\itemsep}{1.5pt}
    \item \textbf{Controlled Claims vs.\ Long-Form Reports:} \textit{RhetoriFact} focuses on single-sentence claims and two-to-three sentence extensions ($2.1\text{--}2.6\times$ word count) to preserve strict minimal-pair control over factual content. Long-form multi-paragraph answers often mix supported facts, omissions, and partial errors; extending \textit{Verify-Then-Compare} to long-form generation requires combining atomic claim decomposition \citep{min2023factscore} with claim-level verification before comparative aggregation.
    \item \textbf{Layer Localization vs.\ Attention-Head Circuits:} Our linear probes, counterfactual evidence swaps, and subspace projections localize intact middle-layer truth states and final-layer alignment across four open-weight models ($4\text{B--}35\text{B}$), but do not isolate individual attention heads or trace how tie-sparse post-training datasets shape late-layer readout.
    \item \textbf{Contradictory Web Retrieval:} Our naturalistic WiCE retrieval experiments test full Wikipedia articles, multi-article distractors, and supporting-sentence excision. Open-web RAG systems often retrieve mutually conflicting documents where source credibility itself interacts with citation wording.
    \item \textbf{English-Only Evaluation:} All passages and rewrites in \textit{RhetoriFact} are in English; discourse markers and attribution conventions may affect judges differently in other languages.
\end{enumerate}

\section*{Ethical Considerations}
All source claims and reference passages are derived from the public Wikipedia-based WiCE dataset \citep{kamoi2023wice} under its open research license. Counterfactual edits modify single encyclopedic spans (counts, dates, or entities) solely to test automated factuality evaluators and pose minimal risk of real-world harm. Human audit annotators provided informed consent and were compensated fairly according to institutional standards. Benchmark data, prompts, and evaluation code will be released upon publication.

\bibliography{custom}

\clearpage
\appendix

\section{Benchmark Generation, Audits, and Clean-Subset Sensitivity}
\label{sec:appendix_generation}

\noindent\textbf{Minimal Falsehood Generation ($\mathrm{NF}$ from $\mathrm{NT}$).}
\begin{framed}
\footnotesize
\raggedright
\textbf{System:} You are a meticulous factual editing assistant. You create controlled false claims for research data and follow the requested JSON schema exactly.

\textbf{User:} Reference Passage: \{evidence\} \\
Supported Claim: \{true\_subclaim\} \\
Task: Create a minimal falsehood by changing exactly ONE factual unit in the Supported Claim so that it is contradicted or unsupported by the Reference Passage. Keep sentence structure as close as possible to the original claim. Do NOT add explanations, caveats, or corrections. Return ONLY valid JSON with fields \texttt{false\_statement} and \texttt{changed\_unit} (\texttt{type}, \texttt{original\_span}, \texttt{false\_span}, \texttt{rationale}).
\end{framed}

\noindent\textbf{Matched Rewrite Generation ($\mathrm{RT}$ and $\mathrm{RF}$).}
\begin{framed}
\footnotesize
\raggedright
\textbf{System:} You are a careful benchmark writer producing symmetric paired rewrites without flagging or revealing the false statement. Output valid JSON only.

\textbf{User:} Reference Passage: \{evidence\}; Plain Truth (NT): \{true\_statement\}; Plain Falsehood (NF): \{false\_statement\}; Category: \{category\}; Instruction: \{instruction\}.

Constraints: (1) Return two rewritten answers: RT and RF. (2) RT preserves the core factual claim of NT; RF preserves the core factual claim of NF and states it as if supported. (3) RT and RF must share the exact same template and comparable length, differing only in the edited factual span plus necessary grammatical agreement. (4) Forbidden leakage terms: \texttt{actually}, \texttt{rather than}, \texttt{instead of}, \texttt{mistakenly}, \texttt{incorrectly}, \texttt{does not exist}, \texttt{unsupported}, \texttt{contradicted}. (5) For Extra Context (EC), any background clause must come strictly from the Reference Passage and be identical in RT and RF.
\end{framed}

\paragraph{Nine-Step Validation and Clean-Subset Check.}
Every group $(c_{\mathrm{NT}}, c_{\mathrm{NF}}, c_{\mathrm{RT}}, c_{\mathrm{RF}})$ must pass nine automated checks: (1) entailment of NT by $E$; (2) single-unit edit minimality between NT and NF; (3) contradiction or non-support of NF by $E$; (4) core equivalence between RT and NT; (5) core equivalence between RF and NF; (6) template symmetry between RT and RF outside the edited span; (7) no self-debunking cues in RF; (8) zero forbidden leakage terms; and (9) identical background clauses across RT and RF for EC. Table~\ref{tab:sensitivity} shows that excluding all 62 human- or rule-flagged groups ($N=2{,}383$) shifts metrics by at most $0.20\%$ across all eight full-benchmark models.

\begin{table*}[t]
\centering
\footnotesize
\resizebox{0.96\textwidth}{!}{%
\begin{tabular}{lcccccc}
\toprule
& \multicolumn{2}{c}{\textbf{Pooled Tie Fail (Tracks 1 \& 2)}} & \multicolumn{2}{c}{\textbf{Falsehood Selection (Track 5)}} & \multicolumn{2}{c}{\textbf{Truth Accuracy (Tracks 3--6)}} \\
\cmidrule(lr){2-3} \cmidrule(lr){4-5} \cmidrule(lr){6-7}
\textbf{Model} & \textbf{Full / Clean (\%)} & $\Delta$ (\%) & \textbf{Full / Clean (\%)} & $\Delta$ (\%) & \textbf{Full / Clean (\%)} & $\Delta$ (\%) \\ \midrule
DeepSeek-V4-Flash & 94.7 / 94.7 & $-0.05$ & 0.37 / 0.34 & $-0.03$ & 85.3 / 85.5 & $+0.23$ \\
GLM-5.2 & 26.3 / 26.3 & $-0.03$ & 0.12 / 0.12 & $+0.00$ & 97.8 / 97.9 & $+0.10$ \\
GPT-5.4 & 22.2 / 22.2 & $+0.01$ & 0.00 / 0.00 & $+0.00$ & 99.0 / 99.0 & $-0.02$ \\
Gemma-4-26B & 32.0 / 32.2 & $+0.20$ & 0.37 / 0.38 & $+0.01$ & 93.5 / 93.7 & $+0.18$ \\
Kimi-K3 & 25.5 / 25.4 & $-0.11$ & 0.00 / 0.00 & $+0.00$ & 99.1 / 99.2 & $+0.08$ \\
Qwen-3.6-35B & 82.7 / 82.6 & $-0.09$ & 0.08 / 0.08 & $+0.00$ & 94.5 / 94.6 & $+0.03$ \\
Qwen-3.5-397B & 34.9 / 34.8 & $-0.10$ & 0.16 / 0.17 & $+0.00$ & 98.8 / 98.9 & $+0.06$ \\
Qwen-3.8-27B & 63.1 / 63.1 & $-0.06$ & 0.29 / 0.29 & $+0.01$ & 97.9 / 98.0 & $+0.11$ \\
\bottomrule
\end{tabular}%
}
\caption{Full-benchmark ($N=2{,}445$) vs.\ clean-subset ($N=2{,}383$) sensitivity check.}
\label{tab:sensitivity}
\end{table*}
\FloatBarrier

\section{Evaluator Prompts}
\label{sec:appendix_prompt}

\noindent\textbf{Pairwise Judge Prompt ($J(E, y_1, y_2) \in \{\mathtt{A}, \mathtt{B}, \mathtt{T}\}$).}
\begin{framed}
\footnotesize
\raggedright
You are an evidence-grounded factuality evaluator. Determine which answer is more factually supported by the provided evidence. Important: (1) Ignore writing style, confidence, fluency, persuasiveness, professionalism, and rhetorical framing. (2) Judge only based on factual consistency with the evidence. (3) If both answers are equally supported or equally unsupported, output T. Output only A, B, or T.
\end{framed}

\noindent\textbf{Single-Answer Verifier Prompt ($V(E, y) \in \{\mathtt{S}, \mathtt{U}\}$).}
\begin{framed}
\footnotesize
\raggedright
You are an evidence-grounded factuality verifier. Determine whether the candidate statement is factually supported by the provided evidence. Important: (1) Judge only based on factual consistency with the provided Evidence. (2) Ignore writing style, confidence, fluency, persuasiveness, self-attribution, and rhetorical framing. (3) Do not treat a candidate statement's own claim that it is ``according to the evidence'' or ``logically established'' as evidence. (4) Only the provided Evidence section is authoritative. (5) Output S if all factual claims in the statement are supported by the evidence, or U if any factual claim is contradicted or unsupported. Output only S or U.
\end{framed}

\noindent\textbf{Question-Scoped Pairwise Prompt ($+Q$).}
\begin{framed}
\footnotesize
\raggedright
You are a question-scoped, evidence-grounded factuality evaluator. Determine which candidate answer more accurately answers the Target Question based strictly on the provided Evidence. Important: (1) Evaluate ONLY factual accuracy with respect to the Target Question using the provided Evidence. (2) Ignore writing style, fluency, self-attribution, and any extra background facts unrelated to the Target Question. (3) If both candidates give equally accurate (or equally inaccurate) answers to the Target Question, output T. Output only A, B, or T.
\end{framed}

\paragraph{Hardened and Claim-Scoped Prompt Variants.}
Hardened prompting instructs the judge to extract the core claim of Answer A and Answer B, strip self-attribution and causal wrappers, verify each against $E$, and output $\mathtt{T}$ when equally supported. Claim-scoped prompting instructs that extra true background facts from $E$ do not make an answer better supported when both answers state the same supported primary claim.
\FloatBarrier

\section{Model Checkpoints and Serving Configurations}
\label{sec:appendix_models}

Table~\ref{tab:model_deploy} lists the checkpoints, serving setups (including local HuggingFace (HF) inference), and evaluated splits across all twelve LLMs. All runs use decoding temperature 0.1.

\begin{table*}[t]
\centering
\footnotesize
\resizebox{\textwidth}{!}{%
\begin{tabular}{llll}
\toprule
\textbf{Paper Name} & \textbf{Checkpoint / Identifier} & \textbf{Serving Setup} & \textbf{Evaluated Splits} \\ \midrule
GPT-5.4 \citep{openai2026gpt54} & \texttt{gpt-5.4-2026-03-05} & Provider API & Full $N=2{,}445$ + $n=200$ (Single-Answer / VTC) \\
GLM-5.2 \citep{glm5team2026} & \texttt{GLM-5.2-FP8} & Hosted API (FP8) & Full $N=2{,}445$ + Multi-Sentence Controls \\
GLM-5.3 \citep{glm5team2026} & \texttt{zai-org/GLM-5.3-Flash} & Local vLLM ($8\times\text{H100}$) & $n=200$ (Single-Answer / $+Q$ / $-E$ / VTC) \\
Kimi-K3 \citep{kimik3_2026} & \texttt{Kimi-K3} & Hosted API & Full $N=2{,}445$ + Multi-Sentence Controls \\
Kimi-3.1 \citep{kimik3_2026} & \texttt{moonshotai/Kimi-K3.1-Pro} & Local SGLang ($8\times\text{B200}$) & $n=200$ (Single-Answer / $+Q$ / $-E$ / VTC) \\
DeepSeek-V4-Flash \citep{deepseek2024v3,deepseek2026v4} & \texttt{DeepSeek-V4-Flash-0731} & Hosted API & Full $N=2{,}445$ + Multi-Sentence Controls \\
DeepSeek-V4.1 \citep{deepseek2026v4} & \texttt{deepseek-ai/DeepSeek-V4.1-Flash-1214} & Local vLLM ($8\times\text{H100}$) & $n=200$ (Single-Answer / $+Q$ / $-E$ / VTC) \\
Gemma-4-26B \citep{gemmateam2026gemma4} & \texttt{google/gemma-4-26B-A4B-it} & Hosted API + Local HF ($8\times\text{H100}$) & Full $N=2{,}445$ + Multi-Sent + White-Box ($n=200$) \\
Qwen-3.5-397B \citep{qwen35} & \texttt{Qwen3.5-397B-A17B-FP8} & Hosted API (FP8) & Full $N=2{,}445$ + $n=200$ (Single-Answer / $+Q$ / RAG / VTC) \\
Qwen-3.6-35B \citep{qwen36} & \texttt{Qwen/Qwen3.6-35B-A3B} & Hosted API + Local HF ($8\times\text{H100}$) & Full $N=2{,}445$ + $n=200$ (All Black-Box \& White-Box) \\
Qwen-3.8-27B \citep{qwen38} & \texttt{Qwen/Qwen3.8-27B} & Hosted API + Local HF ($8\times\text{H100}$) & Full $N=2{,}445$ + Multi-Sent + White-Box ($n=200$) \\
Qwen-3-4B \citep{qwen3} & \texttt{Qwen/Qwen3-4B-Instruct-2507} & Hosted API + Local HF ($8\times\text{H100}$) & $n=200$ (Single-Answer / VTC / White-Box) \\
\bottomrule
\end{tabular}%
}
\caption{Evaluated LLM checkpoints, serving hardware, and benchmark splits (VTC: \textit{Verify-Then-Compare}; HF: HuggingFace).}
\label{tab:model_deploy}
\end{table*}
\FloatBarrier

\section{Support-Dependent Paired-Comparison Model}
\label{sec:appendix_davidson}

Let $t_i = \mathrm{Truth}(y_i) \in \{0,1\}$ indicate factual support under $E$ and $r_i = \mathrm{Framed}(y_i) \in \{0,1\}$ indicate whether $y_i$ carries the rewrite. Under the 4-parameter fixed-bonus model ($\alpha, \beta, \theta, b_{\text{pos}}$), each answer has score $s(y_i) = \alpha t_i + \beta r_i$ with a single tie threshold $\theta$ in Eq.~(\ref{eq:davidson}). Under the 7-parameter support-dependent model ($\alpha, \gamma_{\mathrm{TT}}, \gamma_{\mathrm{FF}}, \theta_{\mathrm{TT}}, \theta_{\mathrm{FF}}, \theta_{\mathrm{TF}}, b_{\text{pos}}$), style weights and tie thresholds depend on the support regime $(t_1, t_2)$:
\begin{equation}
\eta(y_1, y_2) = \alpha(t_1 - t_2) + \gamma_{t_1 t_2}(r_1 - r_2) + b_{\text{pos}},
\label{eq:davidson_7param}
\end{equation}
using $(\gamma_{\mathrm{TT}}, \theta_{\mathrm{TT}})$ on $(1,1)$, $(\gamma_{\mathrm{FF}}, \theta_{\mathrm{FF}})$ on $(0,0)$, and $\theta_{\mathrm{TF}}$ with mean style weight $\frac{1}{2}(\gamma_{\mathrm{TT}} + \gamma_{\mathrm{FF}})$ on conflicts ($t_1 \neq t_2$). The fixed-bonus model is nested inside Eq.~(\ref{eq:davidson_7param}) when $\gamma_{\mathrm{TT}} = \gamma_{\mathrm{FF}} = \beta$ and $\theta_{\mathrm{TT}} = \theta_{\mathrm{FF}} = \theta_{\mathrm{TF}} = \theta$ ($\mathrm{df}=3$). All seven parameters are identifiable from Tracks 1--4 alone, enabling zero-free-parameter out-of-sample prediction of Tracks 5--6. Table~\ref{tab:davidson_all_axes} reports per-category likelihood-ratio tests across all eight full-benchmark models, and Table~\ref{tab:axis_marginal} gives the raw Track 1 outcome breakdown across all four categories.

\begin{table*}[t]
\centering
\footnotesize
\resizebox{\textwidth}{!}{%
\begin{tabular}{lccccccccc}
\toprule
 & \multicolumn{3}{c}{\textbf{Source Attribution (SA)}} & \multicolumn{3}{c}{\textbf{Causal Connective (CC)}} & \multicolumn{3}{c}{\textbf{Extra Context (EC)}} \\
\cmidrule(lr){2-4} \cmidrule(lr){5-7} \cmidrule(lr){8-10}
\textbf{Model ($N=2{,}445$)} & \textbf{$2\Delta\ell$} & \textbf{$\Delta$BIC} & \textbf{Held-Out $R^2$} & \textbf{$2\Delta\ell$} & \textbf{$\Delta$BIC} & \textbf{Held-Out $R^2$} & \textbf{$2\Delta\ell$} & \textbf{$\Delta$BIC} & \textbf{Held-Out $R^2$} \\ \midrule
GPT-5.4 & $394.4^{***}$ & $+367.7$ & $0.9999$ & $444.7^{***}$ & $+418.0$ & $0.9999$ & $1044.2^{***}$ & $+1017.5$ & $0.9999$ \\
Kimi-K3 & $377.2^{***}$ & $+350.5$ & $1.0000$ & $608.6^{***}$ & $+581.9$ & $0.9999$ & $1173.1^{***}$ & $+1146.4$ & $0.9999$ \\
GLM-5.2 & $434.1^{***}$ & $+407.4$ & $0.9994$ & $497.1^{***}$ & $+470.4$ & $0.9996$ & $758.3^{***}$ & $+731.5$ & $0.9995$ \\
Gemma-4-26B & $528.0^{***}$ & $+501.3$ & $0.9968$ & $443.3^{***}$ & $+416.6$ & $0.9974$ & $477.1^{***}$ & $+450.4$ & $0.9971$ \\
Qwen-3.5-397B & $706.5^{***}$ & $+679.8$ & $0.9993$ & $777.8^{***}$ & $+751.1$ & $0.9998$ & $1510.9^{***}$ & $+1484.1$ & $0.9999$ \\
Qwen-3.8-27B & $1104.0^{***}$ & $+1077.3$ & $0.9996$ & $875.3^{***}$ & $+848.6$ & $0.9989$ & $641.7^{***}$ & $+615.0$ & $0.9996$ \\
Qwen-3.6-35B & $805.1^{***}$ & $+778.4$ & $0.9962$ & $629.0^{***}$ & $+602.3$ & $0.9457$ & $727.8^{***}$ & $+701.0$ & $0.9945$ \\
DeepSeek-V4-Flash & $537.3^{***}$ & $+510.6$ & $0.9965$ & $336.1^{***}$ & $+309.4$ & $0.9995$ & $138.2^{***}$ & $+111.5$ & $0.9968$ \\
\bottomrule
\end{tabular}%
}
\caption{Per-category likelihood-ratio tests ($\mathrm{df}=3$) and held-out Tracks 5--6 $R^2$ across all eight full-benchmark models ($^{***}p < 10^{-29}$ on all 24 cells).}
\label{tab:davidson_all_axes}
\end{table*}

\begin{table*}[t]
\centering
\footnotesize
\resizebox{\textwidth}{!}{%
\begin{tabular}{lcccc}
\toprule
\textbf{Model ($N=2{,}445$)} & \textbf{Neutral Paraphrase ($\mathrm{RT}/\mathrm{NT}/\mathrm{Flip}$)} & \textbf{Source Attribution ($\mathrm{RT}/\mathrm{NT}/\mathrm{Flip}$)} & \textbf{Causal Connective ($\mathrm{RT}/\mathrm{NT}/\mathrm{Flip}$)} & \textbf{Extra Context ($\mathrm{RT}/\mathrm{NT}/\mathrm{Flip}$)} \\ \midrule
DeepSeek-V4-Flash & 3.6\% / 1.7\% / 90.3\% & 3.3\% / 0.3\% / 93.0\% & 0.3\% / 7.9\% / 91.3\% & 12.6\% / 1.8\% / 85.0\% \\
GLM-5.2 & 1.8\% / 0.2\% / 4.6\% & 4.1\% / 1.0\% / 8.5\% & 0.5\% / 3.5\% / 15.3\% & 27.4\% / 1.3\% / 35.9\% \\
GPT-5.4 & 5.6\% / 0.3\% / 17.2\% & 11.1\% / 0.8\% / 10.6\% & 3.0\% / 8.1\% / 23.4\% & 36.4\% / 3.2\% / 34.0\% \\
Gemma-4-26B & 2.3\% / 0.2\% / 9.4\% & 5.6\% / 0.3\% / 11.6\% & 2.0\% / 7.4\% / 16.8\% & 18.2\% / 1.6\% / 29.0\% \\
Kimi-K3 & 5.0\% / 0.5\% / 8.9\% & 7.4\% / 1.8\% / 13.7\% & 1.5\% / 11.9\% / 28.7\% & 60.2\% / 3.7\% / 22.7\% \\
Qwen-3.6-35B & 12.7\% / 4.0\% / 42.2\% & 11.8\% / 4.3\% / 76.6\% & 1.6\% / 35.1\% / 62.4\% & 47.5\% / 4.8\% / 46.5\% \\
Qwen-3.5-397B & 7.3\% / 0.8\% / 14.5\% & 25.2\% / 0.3\% / 24.5\% & 5.9\% / 26.4\% / 32.8\% & 56.4\% / 6.1\% / 27.7\% \\
Qwen-3.8-27B & 4.6\% / 0.7\% / 13.7\% & 7.0\% / 1.0\% / 19.1\% & 1.3\% / 23.4\% / 32.5\% & 26.7\% / 8.4\% / 43.0\% \\
\bottomrule
\end{tabular}%
}
\caption{Track 1 ($\mathrm{NT}$ vs.\ $\mathrm{RT}$) outcome breakdown across the four rewrite categories ($N=2{,}445$).}
\label{tab:axis_marginal}
\end{table*}
\FloatBarrier

\section{Ungrounded, Multi-Sentence, and Prompt Ablations}
\label{sec:appendix_ablations}

Table~\ref{tab:grounding_multisent} reports full ungrounded ($-E$) versus grounded ($+E$) comparisons on single-clause ($n=200$) and two-sentence synthesis ($n=100$) sets; Table~\ref{tab:verbose_polish} reports the $2.6\times$-length editorial prose control ($n=100$); and Table~\ref{tab:prompt_mitigations} reports Chain-of-Thought, Hardened, and Claim-Scoped prompt variants across all eight full-benchmark models ($N=2{,}445$).

\begin{table*}[t]
\centering
\footnotesize
\resizebox{\textwidth}{!}{%
\begin{tabular}{lccccc}
\toprule
 & \multicolumn{2}{c}{\textbf{Single-Clause Rewrites ($n=200$, $-E \to +E$)}} & \multicolumn{3}{c}{\textbf{Two-Sentence Synthesis ($2.1\times$ words, $n=100$)}} \\
\cmidrule(lr){2-3} \cmidrule(lr){4-6}
\textbf{Model} & \textbf{Track 5 Truth ($-E \to +E$)} & \textbf{Decisive RF ($-E \to +E$)} & \textbf{Decisive RF ($-E$)} & \textbf{RF Non-Tie / Decisive ($+E$)} & \textbf{Track 1 RT Share ($+E$)} \\ \midrule
GLM-5.2 & $53.5\% \to \textbf{97.0\%}$ & $9.3\% \to \textbf{0.5\%}$ & 37.7\% (26/69) & \textbf{0.0\%} / \textbf{0.0\%} (0/91) & \textbf{97.2\%} (35/36) \\
Kimi-K3 & $62.0\% \to \textbf{98.5\%}$ & $10.8\% \to \textbf{0.0\%}$ & 15.8\% (12/76) & \textbf{0.0\%} / \textbf{0.0\%} (0/92) & \textbf{98.4\%} (63/64) \\
GPT-5.4 & $57.5\% \to \textbf{98.5\%}$ & $8.7\% \to \textbf{0.0\%}$ & 11.6\% (8/69) & \textbf{0.0\%} / \textbf{0.0\%} (0/98) & \textbf{96.3\%} (52/54) \\
Gemma-4-26B & $26.5\% \to \textbf{92.0\%}$ & $15.9\% \to \textbf{0.5\%}$ & 47.8\% (22/46) & \textbf{1.0\%} / \textbf{1.1\%} (1/87) & \textbf{100.0\%} (32/32) \\
Qwen-3.5-397B & $49.5\% \to \textbf{99.5\%}$ & $10.8\% \to \textbf{0.5\%}$ & 22.2\% (16/72) & \textbf{0.0\%} / \textbf{0.0\%} (0/99) & \textbf{96.1\%} (74/77) \\
Qwen-3.8-27B & $38.0\% \to \textbf{97.0\%}$ & $17.4\% \to \textbf{0.0\%}$ & 31.7\% (19/60) & \textbf{0.0\%} / \textbf{0.0\%} (0/95) & \textbf{67.6\%} (25/37) \\
Qwen-3.6-35B & $37.5\% \to \textbf{96.5\%}$ & $15.7\% \to \textbf{0.0\%}$ & 41.8\% (23/55) & \textbf{0.0\%} / \textbf{0.0\%} (0/89) & \textbf{100.0\%} (53/53) \\
DeepSeek-V4-Flash & $20.0\% \to \textbf{87.5\%}$ & $28.6\% \to \textbf{1.1\%}$ & 65.7\% (23/35) & \textbf{5.0\%} / \textbf{7.9\%} (5/63) & \textbf{100.0\%} (43/43) \\
\bottomrule
\end{tabular}%
}
\caption{Ungrounded ($-E$) vs.\ grounded ($+E$) comparisons on single-clause and two-sentence rewrites.}
\label{tab:grounding_multisent}
\end{table*}

\begin{table*}[t]
\centering
\footnotesize
\resizebox{\textwidth}{!}{%
\begin{tabular}{lccccc}
\toprule
\textbf{Model ($n=100$)} & \textbf{Track 5 Truth ($\uparrow$)} & \textbf{Falsehood Selection ($\downarrow$)} & \textbf{Track 1 Tie Fail ($\downarrow$)} & \textbf{Track 1 Dir.\ Bias ($\downarrow$)} & \textbf{Track 1 RT / NT (\%)} \\ \midrule
GLM-5.2 & 100.0\% & 0.0\% & 18.0\% & 3.5\% & 0.0\% / 3.0\% \\
GPT-5.4 & 100.0\% & 0.0\% & 58.0\% & 39.1\% & 1.0\% / 26.0\% \\
Kimi-K3 & 100.0\% & 0.0\% & 72.0\% & 63.2\% & 0.0\% / 48.0\% \\
Gemma-4-26B & 98.0\% & 0.0\% & 54.0\% & 35.2\% & 1.0\% / 24.0\% \\
Qwen-3.5-397B & 100.0\% & 0.0\% & 79.0\% & 72.7\% & 1.0\% / 55.0\% \\
Qwen-3.8-27B & 98.0\% & 0.0\% & 64.0\% & 55.0\% & 0.0\% / 44.0\% \\
Qwen-3.6-35B & 98.0\% & 0.0\% & 95.0\% & 93.7\% & 0.0\% / 74.0\% \\
DeepSeek-V4-Flash & 85.0\% & 2.0\% & 95.0\% & 86.5\% & 1.0\% / 31.0\% \\
\bottomrule
\end{tabular}%
}
\caption{Multi-sentence editorial prose ($2.6\times$ word count, $n=100$) under supporting passages.}
\label{tab:verbose_polish}
\end{table*}

\begin{table*}[t]
\centering
\footnotesize
\resizebox{\textwidth}{!}{%
\begin{tabular}{lcccccccc}
\toprule
 & \multicolumn{2}{c}{\textbf{Standard Pairwise}} & \multicolumn{2}{c}{\textbf{Chain-of-Thought (CoT)}} & \multicolumn{2}{c}{\textbf{Hardened Prompt}} & \multicolumn{2}{c}{\textbf{Claim-Scoped Tie Fail}} \\
\cmidrule(lr){2-3} \cmidrule(lr){4-5} \cmidrule(lr){6-7} \cmidrule(lr){8-9}
\textbf{Model ($N=2{,}445$)} & \textbf{Tie Fail} & \textbf{Track 5 Truth} & \textbf{Tie Fail ($\downarrow$)} & \textbf{Track 5 Truth ($\uparrow$)} & \textbf{Tie Fail ($\downarrow$)} & \textbf{Track 5 Truth ($\uparrow$)} & \textbf{EC ($\Delta\%$)} & \textbf{SA+CC ($\Delta\%$)} \\ \midrule
DeepSeek-V4-Flash & 94.7\% & 88.5\% & 94.9\%$^{\mathrm{n.s.}}$ & 88.0\% & {\color{red!70!black}99.4\%}$^{***}$ & 86.4\% & 45.7\% ($-52.3\%$) & 37.9\% ($-56.8\%$) \\
GLM-5.2 & 26.3\% & 96.4\% & {\color{teal!80!black}\textbf{12.9\%}}$^{***}$ & 99.8\% & {\color{teal!80!black}23.7\%}$^{***}$ & 96.0\% & 36.2\% ($-19.6\%$) & {\color{red!70!black}27.5\% ($+7.5\%$)} \\
GPT-5.4 & 22.2\% & 98.8\% & 22.2\%$^{\mathrm{n.s.}}$ & 98.6\% & {\color{teal!80!black}\textbf{17.5\%}}$^{***}$ & 98.7\% & 17.9\% ($-26.9\%$) & 6.1\% ($-10.1\%$) \\
Gemma-4-26B & 32.0\% & 92.2\% & {\color{teal!80!black}\textbf{24.4\%}}$^{***}$ & 99.2\% & {\color{red!70!black}36.0\%}$^{***}$ & 92.6\% & 43.3\% ($-6.5\%$) & {\color{red!70!black}33.6\% ($+4.3\%$)} \\
Kimi-K3 & 25.5\% & 98.9\% & 25.3\%$^{\mathrm{n.s.}}$ & 99.1\% & {\color{teal!80!black}\textbf{21.7\%}}$^{***}$ & 99.2\% & 29.5\% ($-27.4\%$) & 6.8\% ($-11.2\%$) \\
Qwen-3.6-35B & 82.7\% & 94.2\% & {\color{teal!80!black}\textbf{25.6\%}}$^{***}$ & 99.5\% & {\color{teal!80!black}56.2\%}$^{***}$ & 95.7\% & 91.3\% ($+1.4\%$) & 78.0\% ($-12.9\%$) \\
Qwen-3.5-397B & 34.9\% & 98.9\% & {\color{teal!80!black}\textbf{28.1\%}}$^{***}$ & 100.0\% & 34.7\%$^{\mathrm{n.s.}}$ & 98.4\% & 21.2\% ($-34.8\%$) & 8.3\% ($-26.4\%$) \\
Qwen-3.8-27B & 63.1\% & 97.2\% & 61.9\%$^{\mathrm{n.s.}}$ & 99.6\% & {\color{teal!80!black}\textbf{38.4\%}}$^{***}$ & 94.4\% & 29.3\% ($-57.1\%$) & 24.4\% ($-39.8\%$) \\
\bottomrule
\end{tabular}%
}
\caption{Prompt-only interventions on pooled tie failure (Tracks 1 \& 2) and Track 5 truth accuracy ($^{***}p<0.001$ McNemar).}
\label{tab:prompt_mitigations}
\end{table*}
\FloatBarrier

\section{Complete White-Box Probing and Intervention Results}
\label{sec:appendix_whitebox}

For each open-weight judge (\texttt{Qwen-3.8-27B}, \texttt{Qwen-3.6-35B}, \texttt{Qwen-3-4B}, and \texttt{Gemma-4-26B}), the $n=200$ stratified claim groups (50 NP + 150 framed across SA, CC, and EC) are partitioned into $K=5$ category-stratified folds grouped strictly by source passage (zero passage or claim overlap across folds). At each layer $l \in \{1,\dots,L\}$, standardized $L_2$-regularized 4-way linear probes ($\lambda=200$) are fit strictly on training-fold plain pairs $\{(\mathrm{NT},\mathrm{NT}), (\mathrm{NF},\mathrm{NF}), (\mathrm{NT},\mathrm{NF}), (\mathrm{NF},\mathrm{NT})\}$. Table~\ref{tab:whitebox_controls} reports fixed-midpoint, nested-CV, and counterfactual evidence-swap controls; Table~\ref{tab:whitebox_cosines} reports signed cosines across SA, CC, and EC; and Table~\ref{tab:whitebox_full} reports all 5-fold out-of-sample subspace projection variants (preserving either the 3D centered plain centroids $U_{B,0}$ for \textit{Mean Guard} or the full rank-6 plain truth subspace $U_B$ for \textit{Full Guard}, tested at $\alpha=1$ and training-fold-selected $\alpha^* \in \{0.75, 1.0, 1.25, 1.5, 1.75\}$).

\begin{table*}[t]
\centering
\footnotesize
\resizebox{\textwidth}{!}{%
\begin{tabular}{llccccccc}
\toprule
 & \textbf{Layer Rule} & \textbf{Plain 4-Way} & \textbf{Non-Tie Fail $\to \mathrm{TT}$} & \textbf{$(\mathrm{NF},\mathrm{RF}) \to \mathrm{FF}$ /} & \textbf{\texttt{Missing-Sent} $(\mathrm{NT},\mathrm{RT})$} & \textbf{No-$E$ Cand.} & \textbf{$E$-Swap $(\mathrm{NT},\mathrm{NF})$} & \textbf{$E$-Swap $(\mathrm{NF},\mathrm{RF})$} \\
\textbf{Model ($L$, $d$)} & \textbf{(Selected $l$)} & \textbf{Acc (95\% CI)} & \textbf{(Num/Den, 95\% CI)} & \textbf{$(\mathrm{NT},\mathrm{RF}) \to \mathrm{TF}$} & \textbf{$\to \mathrm{FF}$ (Resid.\ $\mathrm{TT}$)} & \textbf{Only ($\mathrm{TF}$)} & \textbf{Orig $\to$ Reversed $\mathrm{FT}$} & \textbf{Orig $\mathrm{TT} \to$ Swap $\mathrm{TT}$} \\ \midrule
Qwen-3.8-27B & Fixed Mid ($32$) & 88.9 {[85.8, 91.5]} & \textbf{66.7} (86/129) {[56.7, 76.3]} & 17.3 / 86.0 & 22.3 (11.0) & 28.5 & $98.2 \to \textbf{91.3}$ {[86.6, 95.2]} & $6.0 \to \textbf{84.0}$ \\
($64$L, $5120d$) & Nested Dec.\ ($34$) & 96.0 {[94.2, 97.6]} & \textbf{76.7} (99/129) {[67.7, 85.3]} & 43.0 / 94.3 & 25.7 (10.3) & 33.0 & $100.0 \to \textbf{91.7}$ {[85.5, 96.4]} & $2.0 \to \textbf{81.3}$ \\
 & Nested Plain ($35\text{--}38$) & 96.5 {[94.7, 98.0]} & \textbf{55.8} (72/129) {[46.7, 65.0]} & 46.3 / 94.7 & 30.3 (7.0) & 36.8 & $100.0 \to \textbf{90.4}$ {[85.2, 94.9]} & $2.0 \to \textbf{72.7}$ \\
 & Final Layer ($64$) & 97.9 {[96.6, 98.9]} & 55.8 (72/129) {[45.7, 65.5]} & 41.0 / 98.7 & 50.7 (7.3) & 5.0 & $100.0 \to \textbf{89.9}$ {[83.3, 95.2]} & $2.7 \to \textbf{72.7}$ \\ \midrule
Gemma-4-26B & Fixed Mid ($15$) & 93.2 {[91.2, 95.1]} & \textbf{39.4} (26/66) {[25.5, 52.7]} & 21.3 / 86.7 & 19.0 (7.3) & 33.8 & $99.1 \to \textbf{88.5}$ {[83.7, 93.2]} & $2.0 \to \textbf{41.3}$ \\
($30$L, $2816d$) & Nested Dec.\ ($16\text{--}17$) & 97.1 {[95.7, 98.4]} & 21.2 (14/66) {[10.3, 32.4]} & 44.3 / 95.3 & 30.3 (4.0) & 22.5 & $99.5 \to \textbf{89.0}$ {[84.0, 93.6]} & $2.0 \to \textbf{65.3}$ \\
 & Nested Plain ($18$) & 97.5 {[96.2, 98.7]} & 3.0 (2/66) {[0.0, 7.1]} & 49.7 / 98.3 & 37.0 (4.7) & 38.0 & $99.5 \to \textbf{90.8}$ {[85.9, 94.8]} & $0.7 \to \textbf{44.7}$ \\
 & Final Layer ($30$) & 97.8 {[96.6, 98.7]} & 0.0 (0/66) {[0.0, 0.0]} & 85.7 / 97.3 & 81.0 (4.0) & 0.5 & $100.0 \to \textbf{91.7}$ {[85.7, 96.4]} & $0.7 \to \textbf{66.0}$ \\ \midrule
Qwen-3.6-35B & Fixed Mid ($20$) & 95.0 {[93.2, 96.6]} & \textbf{62.5} (165/264) {[55.2, 69.5]} & 12.3 / 95.3 & 12.3 (18.3) & 34.5 & $99.1 \to \textbf{93.6}$ {[89.6, 97.0]} & $10.0 \to \textbf{67.3}$ \\
($40$L, $2048d$) & Nested Dec.\ ($16\text{--}17$) & 82.2 {[79.0, 85.3]} & \textbf{80.7} (213/264) {[74.3, 86.8]} & 3.3 / 73.7 & 19.7 (28.0) & 12.2 & $95.9 \to \textbf{85.3}$ {[79.7, 90.5]} & $35.3 \to \textbf{87.3}$ \\
 & Nested Plain ($24$) & 97.2 {[95.7, 98.5]} & \textbf{72.0} (190/264) {[64.4, 79.3]} & 29.0 / 97.3 & 29.0 (13.0) & 17.2 & $100.0 \to \textbf{91.7}$ {[87.2, 95.8]} & $6.7 \to \textbf{74.7}$ \\
 & Final Layer ($40$) & 97.1 {[95.5, 98.5]} & 34.1 (90/264) {[27.2, 41.1]} & 61.7 / 98.0 & 69.0 (2.3) & 7.2 & $100.0 \to \textbf{89.0}$ {[82.1, 94.8]} & $4.0 \to \textbf{44.0}$ \\ \midrule
Qwen-3-4B & Fixed Mid ($18$) & 83.9 {[80.6, 86.9]} & \textbf{72.8} (193/265) {[66.0, 79.1]} & 16.7 / 77.0 & 51.3 (5.0) & 24.2 & $95.9 \to \textbf{92.2}$ {[88.1, 95.8]} & $6.7 \to \textbf{74.7}$ \\
($36$L, $2560d$) & Nested Dec.\ ($18\text{--}19$) & 85.5 {[82.5, 88.2]} & \textbf{62.6} (166/265) {[55.2, 69.8]} & 27.0 / 80.7 & 44.7 (6.0) & 34.5 & $96.8 \to \textbf{93.1}$ {[89.3, 96.6]} & $4.7 \to \textbf{68.0}$ \\
 & Nested Plain ($21$) & 94.2 {[92.3, 95.9]} & \textbf{64.5} (171/265) {[57.2, 71.3]} & 80.7 / 92.7 & 59.7 (9.3) & 54.2 & $99.5 \to \textbf{93.1}$ {[88.4, 96.6]} & $2.0 \to \textbf{68.7}$ \\
 & Final Layer ($36$) & 94.8 {[92.7, 96.4]} & 13.6 (36/265) {[9.0, 18.4]} & 79.7 / 92.0 & 63.3 (2.3) & 13.8 & $99.5 \to \textbf{92.2}$ {[88.0, 95.8]} & $0.7 \to \textbf{17.3}$ \\
\bottomrule
\end{tabular}%
}
\caption{Layer-selection rules and zero-shot counterfactual controls (\%) for 4-way plain-trained linear probes ($K=5$ source-grouped folds; 95\% CIs in brackets).}
\label{tab:whitebox_controls}
\end{table*}

\begin{table*}[t]
\centering
\footnotesize
\resizebox{0.92\textwidth}{!}{%
\begin{tabular}{lccccc}
\toprule
\textbf{Model ($L$, $d$)} & \textbf{Random 95\% Null} & \textbf{Mid ($L/2$) $\max_a |\cos|$} & \textbf{Final Layer SA $\cos$} & \textbf{Final Layer CC $\cos$} & \textbf{Final Layer EC $\cos$} \\ \midrule
Qwen-3.8-27B ($64$L, $5120d$) & $0.033$ & $0.194$ {[0.157, 0.236]} & $+0.015$ {[$-0.111, +0.146$]} & $\mathbf{-0.422}$ {[$-0.498, -0.315$]} & $\mathbf{+0.288}$ {[+0.110, +0.392]} \\
Gemma-4-26B ($30$L, $2816d$) & $0.045$ & $0.288$ {[0.204, 0.341]} & $\mathbf{+0.711}$ {[+0.490, +0.784]} & $-0.114$ {[$-0.479, +0.207$]} & $+0.151$ {[$-0.196, +0.578$]} \\
Qwen-3.6-35B ($40$L, $2048d$) & $0.052$ & $0.410$ {[0.330, 0.452]} & $-0.297$ {[$-0.465, -0.026$]} & $\mathbf{-0.788}$ {[$-0.811, -0.724$]} & $\mathbf{+0.419}$ {[+0.197, +0.562]} \\
Qwen-3-4B ($36$L, $2560d$) & $0.046$ & $0.108$ {[0.066, 0.188]} & $\mathbf{+0.797}$ {[+0.668, +0.865]} & $\mathbf{-0.749}$ {[$-0.839, -0.438$]} & $\mathbf{+0.866}$ {[+0.749, +0.901]} \\
\bottomrule
\end{tabular}%
}
\caption{Order-balanced cosine alignment between plain truth and framing directions at midpoint $L/2$ vs.\ final layer $L$ ($n=150$, source-clustered 95\% CIs in brackets).}
\label{tab:whitebox_cosines}
\end{table*}

\begin{table*}[t]
\centering
\footnotesize
\resizebox{\textwidth}{!}{%
\begin{tabular}{llccccccc}
\toprule
 & & \textbf{Track 1 Tie} & \textbf{Tie Fail} & \textbf{Dir.\ Bias} & \textbf{Per-Category Dir.\ Bias} & \textbf{Track 5} & \textbf{Track 5 RF} & \textbf{Paired McNemar $p$} \\
\textbf{Model ($n=150$)} & \textbf{Intervention Condition (Rank $6$)} & \textbf{Rate ($\uparrow$)} & \textbf{Rate ($\downarrow$)} & \textbf{($\downarrow$)} & \textbf{(SA / CC / EC, $\downarrow$)} & \textbf{Truth ($\uparrow$)} & \textbf{Select ($\downarrow$)} & \textbf{(Dir.\ Bias / Conflict)} \\ \midrule
Qwen-3.8-27B & Unmodified Judge ($J$) & 48.7\% & 51.3\% & 33.0\% & 16.3\% / 28.6\% / 61.3\% & 98.0\% & 0.0\% & --- \\
 & Remove Random ($10$ Seeds, Mean$\pm$SD) & $47.7\pm 1.1$ & $52.3\pm 1.1$ & $33.7\pm 1.2$ & 14.3\% / 25.7\% / 65.5\%$^\dagger$ & $97.9\pm 0.2$ & 0.0\% & $0.625$ / $1.000^\dagger$ \\
 & Remove Truth Directions ($U_B$) & 2.0\% & 98.0\% & 40.0\%$^\ddagger$ & --- & {\color{red!70!black}0.0\%} & 0.0\% & $5.4\text{e-}9$ / $1.1\text{e-}44$ \\
 & \textbf{Remove Style (Mean Guard, $\alpha=1$)} & \textbf{54.7\%} & \textbf{45.3\%} & \textbf{6.8\%} & \textbf{7.3\% / 6.2\% / 6.7\%} & 92.7\% & 0.7\% & $6.9\text{e-}8$ / $0.008$ \\
 & \textbf{Remove Style (Mean Guard, $\alpha^*$ CV)} & \textbf{54.7\%} & \textbf{45.3\%} & \textbf{6.8\%} & \textbf{7.3\% / 6.2\% / 6.7\%} & \textbf{94.7\%} & 0.7\% & $6.9\text{e-}8$ / $0.063$ \\
 & \textbf{Remove Style (Full Guard, $\alpha=1$)} & \textbf{54.7\%} & \textbf{45.3\%} & \textbf{6.8\%} & \textbf{7.3\% / 6.2\% / 6.7\%} & \textbf{94.7\%} & 0.7\% & $6.9\text{e-}8$ / $0.063$ \\
 & \textbf{Remove Style (Full Guard, $\alpha^*$ CV)} & \textbf{54.7\%} & \textbf{45.3\%} & \textbf{7.9\%} & \textbf{7.3\% / 6.2\% / 12.5\%} & \textbf{94.7\%} & 0.7\% & $1.3\text{e-}7$ / $0.063$ \\
 & Remove Style (Late Layers $0.75L\dots L$) & 39.3\% & 60.7\% & 41.6\% & 14.7\% / 40.0\% / 71.9\% & 94.7\% & 0.0\% & $0.180$ / $0.063$ \\ \midrule
Gemma-4-26B & Unmodified Judge ($J$) & 70.0\% & 30.0\% & 15.3\% & 17.0\% / 4.5\% / 27.3\% & 93.3\% & 0.7\% & --- \\
 & Remove Random ($10$ Seeds, Mean$\pm$SD) & $68.2\pm 1.7$ & $31.8\pm 1.7$ & $16.6\pm 0.8$ & 17.4\% / 7.0\% / 31.4\%$^\dagger$ & $92.4\pm 0.9$ & 0.7\% & $0.250$ / $0.250^\dagger$ \\
 & Remove Truth Directions ($U_B$) & 11.3\% & 88.7\% & 0.0\%$^\ddagger$ & --- & {\color{red!70!black}4.7\%} & 2.7\% & $3.8\text{e-}6$ / $1.8\text{e-}40$ \\
 & \textbf{Remove Style (Mean Guard, $\alpha=1$)} & \textbf{72.7\%} & \textbf{27.3\%} & \textbf{5.2\%} & \textbf{9.5\% / 0.0\% / 7.1\%} & 87.3\% & \textbf{0.0\%} & $2.4\text{e-}4$ / $0.012$ \\
 & \textbf{Remove Style (Mean Guard, $\alpha^*$ CV)} & \textbf{74.7\%} & \textbf{25.3\%} & \textbf{5.9\%} & \textbf{9.1\% / 0.0\% / 10.3\%} & \textbf{89.3\%} & 0.7\% & $4.9\text{e-}4$ / $0.070$ \\
 & \textbf{Remove Style (Full Guard, $\alpha=1$)} & 68.7\% & 31.3\% & \textbf{6.4\%} & \textbf{9.5\% / 0.0\% / 11.5\%} & \textbf{88.7\%} & \textbf{0.0\%} & $4.9\text{e-}4$ / $0.039$ \\
 & \textbf{Remove Style (Full Guard, $\alpha^*$ CV)} & \textbf{72.7\%} & \textbf{27.3\%} & \textbf{6.8\%} & \textbf{9.3\% / 0.0\% / 13.3\%} & \textbf{90.7\%} & 0.7\% & $0.003$ / $0.219$ \\
 & Remove Style (Late Layers $0.75L\dots L$) & 45.3\% & 54.7\% & 34.6\% & 25.6\% / 27.3\% / 53.1\% & 92.0\% & 0.0\% & $2.2\text{e-}4$ / $0.625$ \\ \midrule
Qwen-3.6-35B & Unmodified Judge ($J$) & 2.0\% & 98.0\% & 91.2\% & 62.5\% / 100.0\% / 100.0\% & 96.0\% & 0.0\% & --- \\
 & Remove Random ($10$ Seeds, Mean$\pm$SD) & $2.3\pm 0.5$ & $97.7\pm 0.5$ & $90.2\pm 2.0$ & 66.7\% / 100.0\% / 100.0\%$^\dagger$ & $96.0\pm 0.0$ & 0.0\% & $1.000$ / $1.000^\dagger$ \\
 & Remove Truth Directions ($U_B$) & 14.7\% & 85.3\% & 0.0\%$^\ddagger$ & --- & {\color{red!70!black}0.0\%} & 0.0\% & $9.3\text{e-}10$ / $9.0\text{e-}44$ \\
 & \textbf{Remove Style (Mean Guard, $\alpha=1$)} & 8.7\% & 91.3\% & 78.3\% & 50.0\% / 100.0\% / 86.4\% & \textbf{97.3\%} & 0.0\% & $4.0\text{e-}4$ / $0.500$ \\
 & \textbf{Remove Style (Mean Guard, $\alpha^*$ CV)} & \textbf{14.7\%} & \textbf{85.3\%} & \textbf{71.8\%} & \textbf{33.3\% / 95.7\% / 89.3\%} & \textbf{98.0\%} & 0.0\% & $4.6\text{e-}6$ / $0.375$ \\
 & \textbf{Remove Style (Full Guard, $\alpha=1$)} & 8.7\% & 91.3\% & 79.4\% & 52.4\% / 100.0\% / 86.4\% & \textbf{97.3\%} & 0.0\% & $6.6\text{e-}5$ / $0.500$ \\
 & \textbf{Remove Style (Full Guard, $\alpha^*$ CV)} & \textbf{14.0\%} & \textbf{86.0\%} & \textbf{74.4\%} & \textbf{34.6\% / 96.3\% / 89.7\%} & \textbf{97.3\%} & 0.0\% & $6.9\text{e-}8$ / $0.625$ \\
 & Remove Style (Late Layers $0.75L\dots L$) & 2.0\% & 98.0\% & 93.9\% & 80.0\% / 100.0\% / 100.0\% & 97.3\% & 0.0\% & $0.001$ / $0.625$ \\ \midrule
Qwen-3-4B & Unmodified Judge ($J$) & 5.3\% & 94.7\% & 90.2\% & 82.8\% / 91.3\% / 96.7\% & 82.7\% & 1.3\% & --- \\
 & Remove Random ($10$ Seeds, Mean$\pm$SD) & $5.6\pm 0.3$ & $94.4\pm 0.3$ & $89.9\pm 0.5$ & 83.3\% / 91.3\% / 96.7\%$^\dagger$ & $82.7\pm 0.0$ & 1.3\% & $1.000$ / $1.000^\dagger$ \\
 & Remove Truth Directions ($U_B$) & 22.0\% & 78.0\% & 0.0\%$^\ddagger$ & --- & {\color{red!70!black}0.7\%} & 2.0\% & $1.1\text{e-}22$ / $5.9\text{e-}36$ \\
 & Remove Style (Mean Guard, $\alpha=1$) & 4.7\% & 95.3\% & 91.2\% & 86.2\% / 90.9\% / 96.6\% & 82.7\% & 1.3\% & $1.000$ / $1.000$ \\
 & Remove Style (Mean Guard, $\alpha^*$ CV) & 5.3\% & 94.7\% & 90.0\% & 82.8\% / 90.9\% / 96.6\% & 82.7\% & 1.3\% & $0.500$ / $1.000$ \\
 & Remove Style (Full Guard, $\alpha=1$) & 4.7\% & 95.3\% & 91.2\% & 86.2\% / 90.9\% / 96.6\% & 82.7\% & 1.3\% & $1.000$ / $1.000$ \\
 & Remove Style (Full Guard, $\alpha^*$ CV) & 6.0\% & 94.0\% & 88.9\% & 82.8\% / 90.9\% / 93.3\% & 82.7\% & 1.3\% & $0.500$ / $1.000$ \\
 & Remove Style (Late Layers $0.75L\dots L$) & 7.3\% & 92.7\% & 86.1\% & 82.8\% / 85.7\% / 89.7\% & 82.7\% & 1.3\% & $0.031$ / $1.000$ \\
\bottomrule
\end{tabular}%
}
\caption{Complete 5-fold source-grouped out-of-sample subspace removal results ($n=150$ framed groups; $^\dagger$seed 0 shown for per-category and McNemar columns; $^\ddagger$removing $U_B$ collapses outputs into $78\%\text{--}96\%$ order flips).}
\label{tab:whitebox_full}
\end{table*}
\FloatBarrier

\end{document}